\documentclass[letterpaper]{article} 
\usepackage{aaai2027}  
\usepackage[hyphens]{url}  
\usepackage{graphicx} 
\usepackage{natbib}  
\usepackage{caption} 
\usepackage{algorithm}
\usepackage{algorithmic}

\usepackage{newfloat}
\usepackage{listings}
\DeclareCaptionStyle{ruled}{labelfont=normalfont,labelsep=colon,strut=off} 
\floatstyle{ruled}
\newfloat{listing}{tb}{lst}{}
\floatname{listing}{Listing}

\usepackage{booktabs}
\usepackage{multirow}

\usepackage{amsmath}
\usepackage{amssymb}

\title{Reconstruction-Based Sobolev Supervision for Time Series Forecasting}
\author{
    Haochen Xu\textsuperscript{\rm 1},
    Linduo Huang\textsuperscript{\rm 2},
    Songqiao Han\textsuperscript{\rm 3}\corresponding,
    Minqi Jiang\textsuperscript{\rm 3}\corresponding
}
\affiliations{
    \textsuperscript{\rm 1}School of Information Management \& Engineering, Shanghai University of Finance and Economics\\
    \textsuperscript{\rm 2}Shenghua Zizhu Academy\\
    \textsuperscript{\rm 3}School of Computing and Artificial Intelligence, Shanghai University of Finance and Economics\\
    han.songqiao@shufe.edu.cn, jiangmq95@163.com
}

\begin{document}

\maketitle

\begin{abstract}
  Standard training objectives for time series forecasting primarily penalize pointwise value errors, providing limited explicit supervision over how predictions evolve over the forecasting horizon. 
  Derivative alignment offers a natural way to capture such temporal evolution, while numerical differentiation of discrete observations is highly sensitive to noise and high-frequency perturbations. 
  We propose Sobolev Loss, a forecasting objective that enables value and derivative supervision through differentiable function reconstruction. 
  Specifically, it reconstructs predicted and target sequences as smooth functions, aligns their reconstructed values and analytic derivatives at the original timestamps, and supervises the reconstruction residuals to preserve information outside the smooth representation. 
  We perform residual autocorrelation diagnostics on the training data to automatically calibrate variable-specific reconstruction bandwidths, avoiding additional validation-based hyperparameter tuning.
  Sobolev Loss modifies only the training objective, leaving model architectures and inference procedures unchanged. 
  Extensive experiments across diverse datasets, forecasting horizons, and forecasting backbones, including deep time-series models and time-series foundation models, demonstrate broad improvements in forecasting accuracy and provide evidence of improved temporal fidelity.
\end{abstract}

\begin{links}
  \link{Code}{https://github.com/ChongERxhc/SobolevLoss}
\end{links}

\section{Introduction}
\begin{figure}[t]
  \centering
  \includegraphics[width=\columnwidth]{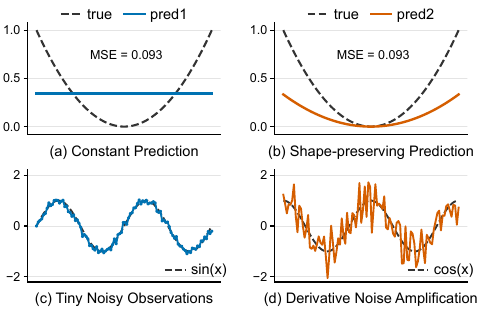}
  \caption{
    Motivation for supervising values and local dynamics.
    (a--b) Two predictions with the same MSE, where only the right one preserves the
    ground-truth temporal pattern.
    (c--d) Direct numerical differentiation amplifies observation noise.
    Dashed curves denote noise-free analytic functions.
  }
  \label{fig:introduction-motivation}
  \vspace{-5mm}
\end{figure}

Time series forecasting (TSF) supports decision-making in a wide range of applications, including energy management \cite{wang2025timeo1,li2025towards,ma2025robust,liu2025efficient}, traffic planning \cite{ma2025less,ma2025causal,liu2025timecma}, and weather prediction \cite{lam2023learning-weather,wu2023interpretable-weather}.
Although forecasting architectures have advanced rapidly—from Transformer-based models \cite{informer,autoformer,patchtst} to linear \cite{Dlinear}, variable-centric \cite{iTransformer}, and periodic-pattern designs \cite{cyclenet,TQNet}, most are still trained primarily with pointwise objectives such as mean squared error (MSE) and mean absolute error (MAE).
These objectives measure numerical discrepancies at individual timestamps, but provide little explicit supervision over how predictions evolve across the forecasting horizon.
As illustrated in Figure~\ref{fig:introduction-motivation}(a--b), two forecasts can achieve the same MSE while exhibiting markedly different temporal behaviors: one collapses the target variation into an almost constant prediction, whereas the other better preserves its curvature and turning pattern. 
This limitation is particularly consequential in direct multi-step forecasting, where the entire future trajectory is generated simultaneously and its evolution is learned indirectly. 
A forecast can therefore be numerically close to the target, yet fail to preserve its temporal evolution, revealing a fundamental gap between pointwise accuracy and trajectory fidelity.

Addressing this limitation requires an objective that supervises not only the forecast values but also their temporal variation. Function values specify the trajectory at individual timestamps, while temporal derivatives characterize its local direction and rate of change. 
Jointly aligning them can therefore constrain pointwise accuracy and local temporal evolution. 
Existing forecasting objectives incorporate temporal preferences through sequence alignment, shape invariance, frequency-domain consistency, and component-wise supervision \cite{soft-dtw,tilde,fredf,PSLoss,dbloss}. However, these methods primarily compare discrete sequences or their transformed representations and do not explicitly construct timestamp-aligned derivative targets. A suitable training objective is therefore needed to derive reliable derivative supervision from discrete and potentially noisy observations.

A straightforward approach is to approximate temporal derivatives using finite differences. However, finite differences accentuate high-frequency components and can amplify measurement noise and local sampling perturbations. As shown in Figure~\ref{fig:introduction-motivation}(c--d), even small deviations from an underlying smooth signal may lead to distorted derivative estimates. Aligning such estimates can thus introduce unstable or misleading supervision, rather than reliably constraining temporal evolution. Obtaining informative derivative targets requires an intermediate representation that is differentiable and less sensitive to local perturbations while remaining aligned with the original forecast timestamps. Differentiable function reconstruction provides such a bridge between discrete observations and reliable derivative supervision.

To instantiate this framework, we use normalized Gaussian kernel regression, which provides smooth reconstructions with closed-form temporal derivatives. Sobolev Loss jointly aligns reconstructed values and analytic temporal derivatives at the original timestamps, providing explicit supervision over temporal evolution without directly differentiating noisy discrete observations. Residual supervision further preserves information outside the smooth representation. We calibrate variable-specific reconstruction bandwidths through residual autocorrelation diagnostics on the training data, avoiding additional validation-based tuning, and keep the resulting operators fixed throughout training. Sobolev Loss thus modifies only the training objective, leaving the forecasting architecture and inference procedure unchanged. Experiments across diverse datasets, forecasting horizons, and forecasting backbones, including deep forecasting models and time-series foundation models, demonstrate broad improvements in forecast accuracy and temporal fidelity.

Our main contributions are summarized as follows:
\begin{itemize}

  \item We propose Sobolev Loss, a general forecasting objective that reconstructs predicted and target sequences as differentiable functions, and jointly aligns their function values and analytic temporal derivatives at the original forecast timestamps. This formulation introduces explicit supervision over temporal evolution without directly differentiating noisy discrete observations.

  \item We develop an information-preserving differentiable reconstruction procedure. Residual supervision retains information attenuated by smoothing, while a variable-specific scale criterion uses residual autocorrelation diagnostics to calibrate reconstruction bandwidths without additional validation-based hyperparameter tuning.

  \item As a general forecasting loss, Sobolev Loss can be combined with diverse forecasting models, including TSFMs, without modifying their architectures or inference procedures. Experiments across multiple datasets and forecasting horizons demonstrate its effectiveness, providing the forecasting community with a general loss objective to improve accuracy and temporal fidelity.

\end{itemize}

\section{Related Work}

\subsection{Time Series Forecasting Models}

Deep time series forecasting has evolved from Transformer-based architectures such as Informer \cite{informer} and Autoformer \cite{autoformer} toward stronger and often lighter designs.
Recent advances include patch-based channel-independent modeling in PatchTST \cite{patchtst}, simple linear decomposition in DLinear \cite{Dlinear}, variable-wise attention in iTransformer \cite{iTransformer}, multi-scale temporal modeling in TimesNet \cite{Timesnet}, and explicit periodic pattern modeling in CycleNet \cite{cyclenet} and TQNet \cite{TQNet}.
Meanwhile, time series foundation models (TSFMs) such as GPT4TS
\cite{gpt4ts} and UniTS \cite{units} explore transferable temporal
representations across forecasting tasks.
Our work is orthogonal to these architectural advances, modifying only the training objective without changing the forecasting backbone or inference procedure.

\subsection{Loss Functions for Time Series Forecasting}

Recent forecasting objectives increasingly encode temporal preferences beyond
numerical agreement. Existing alternatives impose sequence alignment
\cite{soft-dtw,DILTA}, frequency-domain consistency \cite{fredf}, or localized
statistical constraints \cite{PSLoss}, while TILDE-Q \cite{tilde} promotes
shape-aware forecasting through transformation-invariant terms. DBLoss
\cite{dbloss} decomposes predictions and targets into trend and seasonal
components and supervises them separately. DTSN \cite{DTSN} introduces
Sobolev-inspired supervision by combining value errors with finite-difference
discrepancies between successive outputs. However, it targets one-step
prediction of discretized chaotic systems, and finite differences remain
sensitive to high-frequency perturbations.

Our method reconstructs differentiable functions from prediction and target
sequences and jointly supervises their function values and analytic temporal
derivatives. This provides noise-attenuated, timestamp-aligned differential
targets for temporal structure supervision, while Residual Loss preserves
information not captured by the reconstruction rather than decomposing it into
predefined components.

\subsection{Kernel-based Function Reconstruction}

Kernel regression is a classical nonparametric estimator.
It provides a natural bridge between discrete observations and continuous
representations by exploiting local temporal neighborhoods.
The Nadaraya--Watson estimator reconstructs smooth functions through normalized
kernel-weighted averaging \cite{nadaraya1964,watson1964}, and has been applied
to extract geometric patterns from noisy time series \cite{lo2000}.
We adopt a Gaussian kernel because it provides a smooth differentiable
reconstruction with closed-form derivatives.
The Gaussian kernel is an implementation choice rather than the methodological
contribution, and can be replaced by any reconstruction that provides sufficient
smoothness and numerically stable derivatives for forecasting supervision.

\begin{figure*}[t]
\centering
\includegraphics[width=\textwidth]{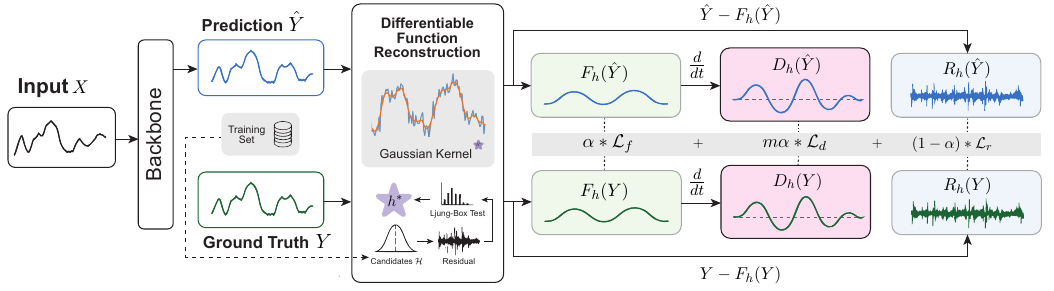}
\caption{Overview of the proposed Sobolev Loss. Prediction and ground truth
  share a Gaussian reconstruction operator whose per-variable bandwidth is
  determined offline from residual diagnostics on training data. Reconstruction
  Function Loss aligns the reconstructed functions, Differential Loss constrains
  their local dynamics, and Residual Loss preserves information not faithfully
  captured by the reconstruction.}
\label{fig:sobolev-overview}
\end{figure*}

\section{Sobolev Loss}

\subsection{Preliminaries}

Let $X\in\mathbb{R}^{B\times L_{\mathrm{in}}\times C}$ denote a batch of
multivariate historical windows, where $B$, $L_{\mathrm{in}}$, and $C$ denote the batch size, lookback length, and number of variables, respectively. A forecasting model $f_\theta$ produces the multi-step prediction
\begin{equation}
\hat{Y}=f_\theta(X),\qquad
\hat{Y},Y\in\mathbb{R}^{B\times L\times C},
\end{equation}
where $Y$ denotes the ground-truth future sequence and $L$ is the forecasting horizon. For two tensors $U,V\in\mathbb{R}^{B\times L\times C}$, we define the mean absolute error and mean squared error as
\begin{equation}
\begin{aligned}
  \ell_1(U,V)
  &:=\frac{1}{BLC}\|U-V\|_1,\\
  \ell_2(U,V)
  &:=\frac{1}{BLC}\|U-V\|_F^2.
\end{aligned}
\end{equation}
The standard forecasting objective is
\begin{equation}
\mathcal{L}_{\mathrm{base}}=\ell_2(\hat{Y},Y).
\end{equation}

\subsection{Method Overview}

Conventional forecasting objectives constrain numerical agreement between predictions and targets, but do not explicitly regulate how the predicted trajectory changes locally over the forecasting horizon.
Derivative alignment can introduce such an optimization constraint; however, finite differences computed directly from noisy discrete observations amplify measurement noise, sampling artifacts, and high-frequency fluctuations.
Sobolev Loss therefore first reconstructs a differentiable representation from each discrete sequence and defines differential supervision within that representation.

As illustrated in Figure~\ref{fig:sobolev-overview}, the same variable-wise reconstruction operator $F_h$ is applied to
the prediction and ground truth, where
$h=(h_1,\ldots,h_C)$ denotes a generic vector of variable-specific bandwidths. Analytically differentiating the reconstructed representation defines the
differential operator $D_h$, while the residual operator
\begin{equation}
R_h(Z)=Z-F_h(Z),
\end{equation}
retains information outside the reconstructed representation.
The resulting objective has a hierarchy: Reconstruction Function Loss
$\mathcal{L}_f$ aligns the reconstructed functions, Differential Loss
$\mathcal{L}_d$ further constrains their local dynamics, and Residual Loss
$\mathcal{L}_r$ preserves residual information.

The bandwidth determines the temporal scales of the reconstructed functions and their derivatives. 
We determine the selected vector $h^*$ offline from residual diagnostics on training data and cache the resulting
operators.
Sobolev Loss modifies only the training objective, leaving the forecasting
backbone and inference procedure unchanged. We use the term
\emph{Sobolev} because the objective jointly constrains function values and
temporal derivatives, rather than because optimization explicitly takes
place in a fully specified Sobolev space.

\subsection{Differentiable Function Reconstruction}

Let $h=(h_1,\ldots,h_C)$ denote the variable-specific bandwidths.
For batch index $b$, variable $c$, continuous temporal coordinate $t$,
and discrete output position $j\in\{1,\ldots,L\}$, we define the
Gaussian kernel and its normalized weight as
\begin{equation}
\begin{aligned}
  k_j(t;h_c)
  &:=\exp\left(-\frac{(t-j)^2}{2h_c^2}\right),\\
  w_j(t;h_c)
  &:=\frac{k_j(t;h_c)}
  {\sum_{r=1}^{L}k_r(t;h_c)}.
\end{aligned}
\end{equation}
The discrete observations $Y_{b,:,c}$ induce the differentiable
temporal function
\begin{equation}
f_{h_c}(t;Y_{b,:,c})
:=\sum_{j=1}^{L}w_j(t;h_c)Y_{b,j,c}.
\end{equation}
Evaluating this function at the original output positions $t=i$
defines the reconstruction operator
\begin{equation}
\begin{aligned}
  \relax[F_h(Y)]_{b,i,c}
  &:=f_{h_c}(i;Y_{b,:,c})\\
  &=[W(h_c)Y_{b,:,c}]_i,
\end{aligned}
\end{equation}
where
\begin{equation}
[W(h_c)]_{i,j}:=w_j(i;h_c).
\end{equation}
We retain the information outside the reconstructed representation through
\begin{equation}
R_h(Y):=Y-F_h(Y).
\end{equation}
The same operators are applied to the prediction and target when constructing
the training loss. 

Because the Gaussian kernel is $C^\infty$ and its normalization denominator
is strictly positive, both $w_j(t;h_c)$ and
$f_{h_c}(t;Y_{b,:,c})$ are differentiable to all orders. Define
\begin{equation}
\begin{aligned}
  a_j(t;h_c)
  &:=\frac{j-t}{h_c^2},\\
  \bar{a}(t;h_c)
  &:=\sum_{r=1}^{L}w_r(t;h_c)a_r(t;h_c).
\end{aligned}
\end{equation}
Differentiating the normalized weight gives
\begin{equation}
\frac{\partial w_j(t;h_c)}{\partial t}
=
w_j(t;h_c)
\left(
  a_j(t;h_c)-\bar{a}(t;h_c)
\right).
\end{equation}
The second term accounts for the derivative of the normalization
denominator and is essential for differentiating the normalized weights,
especially near the boundaries.
Evaluating this derivative at $t=i$ defines
\begin{equation}
[W_1(h_c)]_{i,j}
:=
\left.
\frac{\partial w_j(t;h_c)}{\partial t}
\right|_{t=i},
\end{equation}
and the sampled temporal derivative is
\begin{equation}
[D_h(Y)]_{b,:,c}
:=
W_1(h_c)Y_{b,:,c}.
\end{equation}
Hence, a single reconstruction provides both function values and their
time-aligned local differential structure. 
For any fixed bandwidth vector $h$, $F_h$, $D_h$, and $R_h$ are linear operators with respect to the sequence values.
Once instantiated at $h=h^*$, their matrices can therefore be precomputed and reused across training batches.
Gaussian kernel regression is adopted as a concrete implementation because it provides a smooth representation with an analytic derivative;
it is not itself the conceptual contribution of the method.
Its low-pass frequency response attenuates high-frequency components, making Gaussian differentiation less sensitive to high-frequency perturbations than direct numerical differentiation, as detailed in Appendix~A.1.

\subsection{Data-Adaptive Reconstruction Scale Determination}
The bandwidth $h_c$ specifies the temporal scale at which a discrete
sequence is represented as a differentiable function. A small bandwidth
preserves fine-grained temporal variations but may overfit local noise and
sampling fluctuations, resulting in unstable derivative estimates. In
contrast, an excessively large bandwidth produces an overly smooth
representation and may remove meaningful temporal dynamics. Therefore, these
contrasting effects make reconstruction scale an important modeling
choice. We determine this scale by examining the information left outside the
reconstruction. Specifically, among a set of candidate scales, we favor the
one whose residual exhibits the least evidence of remaining temporal
autocorrelation. This criterion favors the reconstructed function that
absorbs predictable autocorrelated structure, without assuming that the
remaining residual is pure noise.

For each candidate bandwidth $\eta\in\mathcal H$, we reconstruct the
training sequence of variable $c$ using $\eta$, compute the resulting residuals, and quantify their remaining serial dependence using Ljung--Box p-values \cite{ljung1978measure}.
The window-averaged score is defined as
\begin{equation}
q(\eta,c)
=
-\frac{1}{N}
\sum_{n=1}^{N}\sum_{k=1}^{K}
\log\left(p_{n,k}(\eta,c)+\epsilon\right),
\end{equation}
where $p_{n,k}(\eta,c)$ denotes the Ljung--Box p-value up to lag $k$
for window $n$ when variable $c$ is reconstructed using bandwidth
$\eta$, and $\epsilon>0$ ensures numerical stability.

The bandwidth for variable $c$ is
selected as
\begin{equation}
h_c^*
=
\arg\min_{\eta\in\mathcal H}q(\eta,c).
\end{equation}

This criterion favors bandwidths whose residuals contain less remaining autocorrelation, allowing the reconstructed function to absorb predictable temporal structure while preserving residual information for later supervision. 
Collecting the selected bandwidths gives
$h^*=(h_1^*,\ldots,h_C^*)$, which is determined offline from training data and cached for subsequent optimization. The reconstruction, differential, and residual operators used in the training objective are then instantiated with $h^*$.
The connection between this score and finite-lag linear predictability is
established in Appendix~A.3.

\subsection{Sobolev Training Objective}

Reconstruction Function Loss aligns the reconstructed functions, Differential Loss further
constrains their local dynamics, and Residual Loss preserves information not
faithfully represented by the reconstruction. These components play distinct and complementary roles.

Their raw forms are
\begin{equation}
\begin{aligned}
  \mathcal L_f^{\mathrm{raw}}
  &:=\ell_1(F_{h^*}(\hat Y),F_{h^*}(Y)),\\
  \mathcal L_d^{\mathrm{raw}}
  &:=\ell_1(D_{h^*}(\hat Y),D_{h^*}(Y)),\\
  \mathcal L_r^{\mathrm{raw}}
  &:=\ell_2(R_{h^*}(\hat Y),R_{h^*}(Y)).
\end{aligned}
\end{equation}
Their first-order interpretation, total-error control, and residual population
target are established in Appendix~A.2.

Because their raw magnitudes may differ substantially, we align the
differential and residual losses to the scale of Reconstruction Function Loss \cite{dbloss}. Specifically, we define
\begin{equation}
\begin{aligned}
  \mathcal L_f
  &:=\mathcal L_f^{\mathrm{raw}},\\
  \mathcal L_u
  &:=\mathcal L_u^{\mathrm{raw}}\,
  \operatorname{sg}\!\left(
    \frac{\mathcal L_f^{\mathrm{raw}}}
    {\mathcal L_u^{\mathrm{raw}}+\epsilon}
  \right),
  \qquad u\in\{d,r\},
\end{aligned}
\end{equation}
where $\operatorname{sg}(\cdot)$ denotes stop-gradient and $\epsilon>0$
ensures numerical stability. The alignment makes the component magnitudes
comparable while preventing gradients from propagating through the scaling
ratios.

The final Sobolev Loss is
\begin{equation}
  \mathcal L_{\mathrm{Sob}}
  =\alpha(\mathcal L_f
  +m\mathcal L_d)
  +(1-\alpha)\mathcal L_r,
\end{equation}
where $\alpha\in(0,1]$ balances differentiable-function supervision
against residual information preservation, while $m\geq0$ controls the
relative strength of Differential Loss within the differentiable-function
supervision.

\begin{table*}[t]
  \centering

  \resizebox{\textwidth}{!}{%
    \begin{tabular}{c|c|cccc|cccc|cccc|cccc|cccc}
    \toprule
    \multicolumn{2}{c|}{Models} & \multicolumn{4}{c|}{Autoformer (\citeyear{autoformer})} & \multicolumn{4}{c|}{DLinear (\citeyear{Dlinear})} & \multicolumn{4}{c|}{PatchTST (\citeyear{patchtst})} & \multicolumn{4}{c|}{iTransformer (\citeyear{iTransformer})} & \multicolumn{4}{c}{TQNet (\citeyear{TQNet})} \\
    \midrule
    \multicolumn{2}{c|}{Loss} & \multicolumn{2}{c}{MSE} & \multicolumn{2}{c|}{Sobolev Loss} & \multicolumn{2}{c}{MSE} & \multicolumn{2}{c|}{Sobolev Loss} & \multicolumn{2}{c}{MSE} & \multicolumn{2}{c|}{Sobolev Loss} & \multicolumn{2}{c}{MSE} & \multicolumn{2}{c|}{Sobolev Loss} & \multicolumn{2}{c}{MSE} & \multicolumn{2}{c}{Sobolev Loss} \\
    \midrule
    \multicolumn{2}{c|}{Metric} & MSE & MAE & MSE & MAE & MSE & MAE & MSE & MAE & MSE & MAE & MSE & MAE & MSE & MAE & MSE & MAE & MSE & MAE & MSE & MAE \\
    \midrule
\multirow{5}[4]{*}{ETTh1} & 96 & 0.504 & 0.483 & \textbf{0.404} & \textbf{0.419} & 0.404 & 0.417 & \textbf{0.395} & \textbf{0.408} & \textbf{0.378} & 0.396 & 0.380 & \textbf{0.388} & \textbf{0.398} & 0.412 & 0.399 & \textbf{0.411} & 0.372 & 0.394 & \textbf{0.370} & \textbf{0.384} \\
 & 192 & 0.556 & 0.517 & \textbf{0.457} & \textbf{0.447} & 0.452 & 0.446 & \textbf{0.443} & \textbf{0.436} & \textbf{0.423} & 0.423 & 0.431 & \textbf{0.417} & 0.450 & 0.443 & \textbf{0.448} & \textbf{0.439} & 0.430 & 0.425 & \textbf{0.423} & \textbf{0.414} \\
 & 336 & \textbf{0.479} & 0.482 & 0.481 & \textbf{0.465} & 0.493 & 0.471 & \textbf{0.480} & \textbf{0.457} & \textbf{0.463} & 0.446 & 0.472 & \textbf{0.437} & 0.497 & 0.469 & \textbf{0.493} & \textbf{0.465} & 0.480 & 0.448 & \textbf{0.466} & \textbf{0.435} \\
 & 720 & 0.576 & 0.550 & \textbf{0.474} & \textbf{0.484} & 0.516 & 0.512 & \textbf{0.493} & \textbf{0.495} & 0.479 & 0.476 & \textbf{0.471} & \textbf{0.461} & 0.524 & 0.505 & \textbf{0.502} & \textbf{0.492} & 0.492 & 0.472 & \textbf{0.470} & \textbf{0.455} \\
\cmidrule{2-22}          & Avg & 0.529 & 0.508 & \textbf{0.454} & \textbf{0.454} & 0.466 & 0.462 & \textbf{0.453} & \textbf{0.449} & \textbf{0.436} & 0.435 & 0.439 & \textbf{0.426} & 0.467 & 0.457 & \textbf{0.460} & \textbf{0.452} & 0.444 & 0.435 & \textbf{0.432} & \textbf{0.422} \\
    \midrule
\multirow{5}[4]{*}{ETTh2} & 96 & 0.499 & 0.486 & \textbf{0.336} & \textbf{0.374} & 0.361 & 0.411 & \textbf{0.303} & \textbf{0.354} & 0.289 & 0.342 & \textbf{0.282} & \textbf{0.328} & 0.298 & 0.348 & \textbf{0.294} & \textbf{0.342} & 0.291 & 0.342 & \textbf{0.284} & \textbf{0.330} \\
 & 192 & 0.649 & 0.552 & \textbf{0.403} & \textbf{0.414} & 0.489 & 0.484 & \textbf{0.389} & \textbf{0.409} & 0.371 & 0.396 & \textbf{0.359} & \textbf{0.378} & 0.380 & 0.398 & \textbf{0.377} & \textbf{0.393} & 0.364 & 0.393 & \textbf{0.354} & \textbf{0.377} \\
 & 336 & 0.718 & 0.620 & \textbf{0.434} & \textbf{0.444} & 0.612 & 0.552 & \textbf{0.450} & \textbf{0.456} & 0.415 & 0.427 & \textbf{0.402} & \textbf{0.414} & \textbf{0.421} & 0.432 & 0.422 & \textbf{0.428} & 0.423 & 0.432 & \textbf{0.409} & \textbf{0.418} \\
 & 720 & 0.961 & 0.696 & \textbf{0.440} & \textbf{0.455} & 0.850 & 0.666 & \textbf{0.539} & \textbf{0.520} & 0.426 & 0.445 & \textbf{0.408} & \textbf{0.429} & 0.429 & 0.446 & \textbf{0.423} & \textbf{0.440} & 0.430 & 0.444 & \textbf{0.417} & \textbf{0.433} \\
\cmidrule{2-22}          & Avg & 0.707 & 0.589 & \textbf{0.403} & \textbf{0.422} & 0.578 & 0.528 & \textbf{0.420} & \textbf{0.435} & 0.375 & 0.402 & \textbf{0.363} & \textbf{0.387} & 0.382 & 0.406 & \textbf{0.379} & \textbf{0.401} & 0.377 & 0.403 & \textbf{0.366} & \textbf{0.390} \\
    \midrule
\multirow{5}[4]{*}{ETTm1} & 96 & 0.466 & 0.469 & \textbf{0.389} & \textbf{0.419} & 0.347 & 0.373 & \textbf{0.332} & \textbf{0.351} & 0.325 & 0.364 & \textbf{0.312} & \textbf{0.340} & 0.344 & 0.378 & \textbf{0.327} & \textbf{0.354} & 0.311 & 0.353 & \textbf{0.302} & \textbf{0.334} \\
 & 192 & \textbf{0.543} & 0.498 & 0.551 & \textbf{0.477} & 0.383 & 0.391 & \textbf{0.376} & \textbf{0.374} & 0.368 & 0.387 & \textbf{0.364} & \textbf{0.370} & 0.383 & 0.395 & \textbf{0.377} & \textbf{0.379} & 0.360 & 0.381 & \textbf{0.354} & \textbf{0.363} \\
 & 336 & 0.881 & 0.626 & \textbf{0.505} & \textbf{0.458} & 0.414 & 0.413 & \textbf{0.406} & \textbf{0.396} & 0.400 & 0.406 & \textbf{0.400} & \textbf{0.393} & 0.421 & 0.419 & \textbf{0.412} & \textbf{0.403} & 0.390 & 0.402 & \textbf{0.386} & \textbf{0.386} \\
 & 720 & 0.668 & 0.550 & \textbf{0.508} & \textbf{0.463} & 0.472 & 0.449 & \textbf{0.466} & \textbf{0.434} & 0.456 & 0.443 & \textbf{0.456} & \textbf{0.427} & 0.487 & 0.456 & \textbf{0.481} & \textbf{0.441} & \textbf{0.451} & 0.439 & 0.452 & \textbf{0.425} \\
\cmidrule{2-22}          & Avg & 0.640 & 0.536 & \textbf{0.488} & \textbf{0.454} & 0.404 & 0.407 & \textbf{0.395} & \textbf{0.389} & 0.387 & 0.400 & \textbf{0.383} & \textbf{0.382} & 0.409 & 0.412 & \textbf{0.399} & \textbf{0.394} & 0.378 & 0.394 & \textbf{0.374} & \textbf{0.377} \\
    \midrule
\multirow{5}[4]{*}{ETTm2} & 96 & 0.285 & 0.346 & \textbf{0.211} & \textbf{0.291} & 0.199 & 0.299 & \textbf{0.182} & \textbf{0.258} & 0.180 & 0.261 & \textbf{0.174} & \textbf{0.252} & 0.185 & 0.269 & \textbf{0.181} & \textbf{0.259} & 0.175 & 0.256 & \textbf{0.167} & \textbf{0.245} \\
 & 192 & 0.299 & 0.348 & \textbf{0.267} & \textbf{0.324} & 0.289 & 0.366 & \textbf{0.245} & \textbf{0.303} & 0.246 & 0.304 & \textbf{0.239} & \textbf{0.295} & 0.253 & 0.313 & \textbf{0.246} & \textbf{0.302} & 0.239 & 0.300 & \textbf{0.232} & \textbf{0.288} \\
 & 336 & 0.363 & 0.387 & \textbf{0.319} & \textbf{0.356} & 0.391 & 0.433 & \textbf{0.307} & \textbf{0.350} & 0.310 & 0.348 & \textbf{0.298} & \textbf{0.333} & 0.319 & 0.353 & \textbf{0.308} & \textbf{0.342} & 0.306 & 0.342 & \textbf{0.294} & \textbf{0.329} \\
 & 720 & 0.512 & 0.471 & \textbf{0.418} & \textbf{0.413} & 0.559 & 0.526 & \textbf{0.411} & \textbf{0.420} & 0.413 & 0.404 & \textbf{0.399} & \textbf{0.392} & 0.416 & 0.409 & \textbf{0.413} & \textbf{0.401} & 0.398 & 0.398 & \textbf{0.390} & \textbf{0.387} \\
\cmidrule{2-22}          & Avg & 0.365 & 0.388 & \textbf{0.303} & \textbf{0.346} & 0.359 & 0.406 & \textbf{0.286} & \textbf{0.333} & 0.288 & 0.329 & \textbf{0.278} & \textbf{0.318} & 0.293 & 0.336 & \textbf{0.287} & \textbf{0.326} & 0.279 & 0.324 & \textbf{0.271} & \textbf{0.312} \\
    \midrule
\multirow{5}[4]{*}{Electricity} & 96 & 0.202 & 0.317 & \textbf{0.194} & \textbf{0.300} & 0.219 & 0.312 & \textbf{0.212} & \textbf{0.294} & 0.185 & 0.275 & \textbf{0.185} & \textbf{0.265} & \textbf{0.150} & 0.241 & 0.150 & \textbf{0.237} & 0.135 & 0.230 & \textbf{0.134} & \textbf{0.224} \\
 & 192 & 0.226 & 0.336 & \textbf{0.219} & \textbf{0.318} & 0.219 & 0.315 & \textbf{0.211} & \textbf{0.297} & 0.190 & 0.280 & \textbf{0.189} & \textbf{0.270} & 0.167 & 0.258 & \textbf{0.165} & \textbf{0.250} & \textbf{0.153} & 0.246 & 0.153 & \textbf{0.241} \\
 & 336 & 0.255 & 0.356 & \textbf{0.227} & \textbf{0.332} & 0.232 & 0.329 & \textbf{0.223} & \textbf{0.310} & 0.206 & 0.295 & \textbf{0.205} & \textbf{0.286} & \textbf{0.180} & 0.273 & 0.180 & \textbf{0.266} & 0.168 & 0.263 & \textbf{0.168} & \textbf{0.257} \\
 & 720 & 0.268 & 0.370 & \textbf{0.252} & \textbf{0.351} & 0.266 & 0.359 & \textbf{0.257} & \textbf{0.339} & 0.248 & 0.328 & \textbf{0.246} & \textbf{0.319} & 0.214 & 0.303 & \textbf{0.213} & \textbf{0.295} & 0.202 & 0.295 & \textbf{0.201} & \textbf{0.284} \\
\cmidrule{2-22}          & Avg & 0.238 & 0.345 & \textbf{0.223} & \textbf{0.325} & 0.234 & 0.329 & \textbf{0.226} & \textbf{0.310} & 0.207 & 0.294 & \textbf{0.206} & \textbf{0.285} & 0.178 & 0.269 & \textbf{0.177} & \textbf{0.262} & 0.164 & 0.259 & \textbf{0.164} & \textbf{0.251} \\
    \midrule
\multirow{5}[4]{*}{Traffic} & 96 & \textbf{0.623} & 0.399 & 0.636 & \textbf{0.388} & 0.723 & 0.444 & \textbf{0.711} & \textbf{0.421} & \textbf{0.471} & 0.304 & 0.488 & \textbf{0.294} & \textbf{0.395} & 0.271 & 0.396 & \textbf{0.256} & 0.412 & 0.261 & \textbf{0.407} & \textbf{0.245} \\
 & 192 & \textbf{0.631} & \textbf{0.400} & 0.704 & 0.420 & 0.674 & 0.424 & \textbf{0.662} & \textbf{0.402} & \textbf{0.472} & 0.303 & 0.485 & \textbf{0.293} & \textbf{0.416} & 0.279 & 0.419 & \textbf{0.265} & 0.430 & 0.271 & \textbf{0.428} & \textbf{0.257} \\
 & 336 & 0.636 & 0.399 & \textbf{0.632} & \textbf{0.374} & 0.681 & 0.426 & \textbf{0.668} & \textbf{0.404} & \textbf{0.488} & 0.310 & 0.501 & \textbf{0.299} & \textbf{0.429} & 0.286 & 0.434 & \textbf{0.272} & 0.447 & 0.278 & \textbf{0.443} & \textbf{0.264} \\
 & 720 & 0.689 & 0.428 & \textbf{0.678} & \textbf{0.395} & 0.722 & 0.444 & \textbf{0.705} & \textbf{0.420} & \textbf{0.523} & 0.328 & 0.537 & \textbf{0.316} & \textbf{0.463} & 0.303 & 0.468 & \textbf{0.291} & 0.488 & 0.297 & \textbf{0.481} & \textbf{0.283} \\
\cmidrule{2-22}          & Avg & \textbf{0.645} & 0.407 & 0.663 & \textbf{0.394} & 0.700 & 0.435 & \textbf{0.686} & \textbf{0.412} & \textbf{0.489} & 0.311 & 0.503 & \textbf{0.300} & \textbf{0.426} & 0.285 & 0.429 & \textbf{0.271} & 0.444 & 0.277 & \textbf{0.440} & \textbf{0.263} \\
    \midrule
\multirow{5}[4]{*}{Weather} & 96 & 0.378 & 0.403 & \textbf{0.217} & \textbf{0.283} & \textbf{0.196} & 0.256 & 0.197 & \textbf{0.245} & 0.173 & 0.214 & \textbf{0.173} & \textbf{0.207} & 0.176 & 0.216 & \textbf{0.171} & \textbf{0.205} & 0.156 & 0.200 & \textbf{0.153} & \textbf{0.190} \\
 & 192 & \textbf{0.295} & 0.353 & 0.299 & \textbf{0.345} & 0.236 & 0.294 & \textbf{0.233} & \textbf{0.278} & 0.224 & 0.259 & \textbf{0.221} & \textbf{0.251} & 0.227 & 0.259 & \textbf{0.220} & \textbf{0.248} & 0.206 & 0.245 & \textbf{0.203} & \textbf{0.237} \\
 & 336 & 0.360 & 0.394 & \textbf{0.337} & \textbf{0.371} & 0.282 & 0.332 & \textbf{0.276} & \textbf{0.314} & 0.282 & 0.301 & \textbf{0.279} & \textbf{0.292} & 0.283 & 0.300 & \textbf{0.278} & \textbf{0.292} & 0.263 & 0.288 & \textbf{0.258} & \textbf{0.278} \\
 & 720 & 0.730 & 0.614 & \textbf{0.428} & \textbf{0.428} & 0.345 & 0.381 & \textbf{0.336} & \textbf{0.361} & 0.356 & 0.348 & \textbf{0.356} & \textbf{0.343} & 0.359 & 0.350 & \textbf{0.355} & \textbf{0.343} & 0.344 & 0.342 & \textbf{0.339} & \textbf{0.333} \\
\cmidrule{2-22}          & Avg & 0.441 & 0.441 & \textbf{0.320} & \textbf{0.357} & 0.265 & 0.316 & \textbf{0.260} & \textbf{0.300} & 0.259 & 0.280 & \textbf{0.257} & \textbf{0.273} & 0.261 & 0.281 & \textbf{0.256} & \textbf{0.272} & 0.242 & 0.269 & \textbf{0.239} & \textbf{0.259} \\
    \bottomrule
    
    \end{tabular}%
    }
    \caption{Long-term multivariate forecasting results. The table reports MSE and MAE for different forecasting horizons $L\in\{96,192,336,720\}$. The input sequence length is 96. The better results are highlighted in \textbf{bold}.}
  \label{tab:main-results}%
\end{table*}%

\begin{table*}[t]
\centering
\resizebox{\textwidth}{!}{%
  \begin{tabular}{c|cccc|cccc|cccc|cccc}
    \toprule
    Dataset & \multicolumn{4}{c|}{CALF} & \multicolumn{4}{c|}{GPT4TS} & \multicolumn{4}{c|}{TTM} & \multicolumn{4}{c}{UniTS} \\
    \midrule
    Loss & \multicolumn{2}{c}{MSE} & \multicolumn{2}{c|}{Sobolev Loss} & \multicolumn{2}{c}{MSE} & \multicolumn{2}{c|}{Sobolev Loss} & \multicolumn{2}{c}{MSE} & \multicolumn{2}{c|}{Sobolev Loss} & \multicolumn{2}{c}{MSE} & \multicolumn{2}{c}{Sobolev Loss} \\
    \midrule
    Metric & MSE & MAE & MSE & MAE & MSE & MAE & MSE & MAE & MSE & MAE & MSE & MAE & MSE & MAE & MSE & MAE \\
    \midrule
    ETTh1 & 0.444 & 0.451 & \textbf{0.431} & \textbf{0.442} & 0.466 & 0.470 & \textbf{0.460} & \textbf{0.466} & 0.397 & 0.420 & \textbf{0.393} & \textbf{0.418} & 0.446 & 0.433 & \textbf{0.443} & \textbf{0.431} \\
    \midrule
    ETTh2 & 0.365 & 0.405 & \textbf{0.365} & \textbf{0.401} & 0.372 & 0.414 & \textbf{0.367} & \textbf{0.408} & \textbf{0.340} & 0.382 & 0.344 & \textbf{0.380} & \textbf{0.387} & 0.405 & 0.389 & \textbf{0.404} \\
    \midrule
    ETTm1 & 0.372 & 0.396 & \textbf{0.355} & \textbf{0.378} & 0.386 & 0.404 & \textbf{0.370} & \textbf{0.389} & \textbf{0.358} & 0.378 & 0.359 & \textbf{0.374} & 0.424 & 0.420 & \textbf{0.414} & \textbf{0.407} \\
    \midrule
    ETTm2 & 0.271 & 0.331 & \textbf{0.259} & \textbf{0.315} & 0.274 & 0.332 & \textbf{0.263} & \textbf{0.319} & 0.260 & 0.315 & \textbf{0.256} & \textbf{0.308} & 0.300 & 0.344 & \textbf{0.288} & \textbf{0.326} \\
    \midrule
    Electricity & 0.176 & 0.273 & \textbf{0.173} & \textbf{0.266} & 0.207 & 0.318 & \textbf{0.198} & \textbf{0.301} & \textbf{0.184} & 0.281 & 0.186 & \textbf{0.280} & \textbf{0.211} & 0.294 & 0.214 & \textbf{0.292} \\
    \midrule
    Traffic & 0.452 & 0.327 & \textbf{0.448} & \textbf{0.316} & 0.433 & 0.309 & \textbf{0.430} & \textbf{0.292} & \textbf{0.497} & 0.348 & 0.519 & \textbf{0.343} & 0.480 & 0.316 & \textbf{0.480} & \textbf{0.309} \\
    \midrule
    Weather & 0.236 & 0.275 & \textbf{0.233} & \textbf{0.268} & 0.252 & 0.292 & \textbf{0.246} & \textbf{0.281} & 0.226 & 0.261 & \textbf{0.226} & \textbf{0.256} & 0.273 & 0.289 & \textbf{0.268} & \textbf{0.282} \\
    \bottomrule
\end{tabular}}
\caption{Results on time series foundation models, averaged over horizons $L\in\{96,192,336,720\}$. Lower values are better.}
\label{tab:tsfm-results}
\vspace{-8pt}
\end{table*}

\begin{table}[t]
\centering
\resizebox{\columnwidth}{!}{%
  \begin{tabular}{c|c|cc|cc|cc}
    \toprule
    \multicolumn{2}{c|}{Loss} & \multicolumn{2}{c|}{TILDE-Q}
    & \multicolumn{2}{c|}{DBLoss}
    & \multicolumn{2}{c}{Sobolev Loss} \\
    \midrule
    \multicolumn{2}{c|}{Metric} & MSE & MAE & MSE & MAE & MSE & MAE \\
    \midrule
    \multirow{5}{*}{ETTm1}
    & 96  & 0.452 & \underline{0.447} & \underline{0.429} & 0.447 & \textbf{0.389} & \textbf{0.419} \\
    & 192 & 0.596 & 0.513 & \underline{0.562} & \underline{0.495} & \textbf{0.551} & \textbf{0.477} \\
    & 336 & \underline{0.553} & \underline{0.499} & 0.572 & 0.502 & \textbf{0.505} & \textbf{0.458} \\
    & 720 & 0.562 & 0.509 & \underline{0.520} & \underline{0.484} & \textbf{0.508} & \textbf{0.463} \\
    \cmidrule{2-8}
    & Avg & 0.541 & 0.492 & \underline{0.521} & \underline{0.482} & \textbf{0.488} & \textbf{0.454} \\
    \midrule
    \multirow{5}{*}{Electricity}
    & 96  & \underline{0.200} & 0.313 & 0.202 & \underline{0.311} & \textbf{0.194} & \textbf{0.300} \\
    & 192 & 0.224 & 0.331 & \underline{0.219} & \underline{0.326} & \textbf{0.219} & \textbf{0.318} \\
    & 336 & 0.242 & 0.346 & \underline{0.227} & \underline{0.336} & \textbf{0.227} & \textbf{0.332} \\
    & 720 & 0.263 & 0.363 & \underline{0.255} & \underline{0.356} & \textbf{0.252} & \textbf{0.351} \\
    \cmidrule{2-8}
    & Avg & 0.232 & 0.338 & \underline{0.226} & \underline{0.332} & \textbf{0.223} & \textbf{0.325} \\
    \midrule
    \multirow{5}{*}{Weather}
    & 96  & \underline{0.259} & \underline{0.310} & 0.292 & 0.333 & \textbf{0.217} & \textbf{0.283} \\
    & 192 & 0.323 & 0.364 & \textbf{0.293} & \textbf{0.337} & \underline{0.299} & \underline{0.345} \\
    & 336 & 0.355 & 0.382 & \textbf{0.332} & \textbf{0.361} & \underline{0.337} & \underline{0.371} \\
    & 720 & 0.448 & 0.448 & \underline{0.439} & \underline{0.436} & \textbf{0.428} & \textbf{0.428} \\
    \cmidrule{2-8}
    & Avg & 0.346 & 0.376 & \underline{0.339} & \underline{0.367} & \textbf{0.320} & \textbf{0.357} \\
    \bottomrule
  \end{tabular}}
  \caption{Comparison with other loss functions using Autoformer. 
  Lower values are better. The best and second-best results are highlighted in
  \textbf{bold} and \underline{underlined}, respectively.}
  \label{tab:loss-comparison}
  \vspace{-8pt}
\end{table}

\begin{table}[t]
  \centering
  \resizebox{\columnwidth}{!}{%
  \begin{tabular}{c|l|cc|cc|cc}
    \toprule
    \multicolumn{2}{c|}{Dataset} & \multicolumn{2}{c|}{ETTh2} & \multicolumn{2}{c|}{ETTm1} & \multicolumn{2}{c}{ETTm2} \\
    \midrule
    \multicolumn{2}{c|}{Metric} & MSE & MAE & MSE & MAE & MSE & MAE \\
    \midrule
    \multirow{4}{*}{Autoformer} & MSE & 0.707 & 0.589 & 0.640 & 0.536 & 0.365 & 0.388 \\
    & MSE $+\mathcal{L}_d$ & 0.418 & 0.436 & 0.584 & 0.511 & 0.307 & 0.349 \\
    & $\mathcal{L}_f+\mathcal{L}_r$ & \underline{0.408} & \underline{0.425} & \underline{0.536} & \underline{0.476} & \underline{0.304} & \underline{0.347} \\
    & Sobolev Loss & \textbf{0.403} & \textbf{0.422} & \textbf{0.488} & \textbf{0.454} & \textbf{0.303} & \textbf{0.346} \\
    \midrule
    \multirow{4}{*}{DLinear} & MSE & 0.578 & 0.528 & 0.404 & 0.407 & 0.359 & 0.406 \\
    & MSE $+\mathcal{L}_d$ & 0.578 & 0.528 & 0.404 & 0.406 & 0.359 & 0.406 \\
    & $\mathcal{L}_f+\mathcal{L}_r$ & \underline{0.437} & \underline{0.442} & \underline{0.397} & \textbf{0.388} & \underline{0.287} & \underline{0.333} \\
    & Sobolev Loss & \textbf{0.420} & \textbf{0.435} & \textbf{0.395} & \underline{0.389} & \textbf{0.286} & \textbf{0.333} \\
    \midrule
    \multirow{4}{*}{PatchTST} & MSE & 0.375 & 0.402 & 0.387 & 0.400 & 0.288 & 0.329 \\
    & MSE $+\mathcal{L}_d$ & 0.366 & 0.394 & 0.387 & 0.400 & 0.283 & 0.327 \\
    & $\mathcal{L}_f+\mathcal{L}_r$ & \underline{0.363} & \underline{0.387} & \underline{0.383} & \underline{0.382} & \underline{0.278} & \textbf{0.317} \\
    & Sobolev Loss & \textbf{0.363} & \textbf{0.387} & \textbf{0.383} & \textbf{0.382} & \textbf{0.278} & \underline{0.318} \\
    \midrule
    \multirow{4}{*}{iTransformer} & MSE & 0.382 & 0.406 & 0.409 & 0.412 & 0.293 & 0.336 \\
    & MSE $+\mathcal{L}_d$ & \underline{0.380} & 0.405 & 0.406 & 0.408 & \underline{0.288} & 0.330 \\
    & $\mathcal{L}_f+\mathcal{L}_r$ & 0.380 & \underline{0.401} & \underline{0.401} & \underline{0.395} & 0.288 & \underline{0.327} \\
    & Sobolev Loss & \textbf{0.379} & \textbf{0.401} & \textbf{0.399} & \textbf{0.394} & \textbf{0.287} & \textbf{0.326} \\
    \midrule
    \multirow{4}{*}{TQNet} & MSE & 0.377 & 0.403 & 0.378 & 0.394 & 0.279 & 0.324 \\
    & MSE $+\mathcal{L}_d$ & 0.377 & 0.402 & \textbf{0.372} & 0.388 & 0.273 & 0.318 \\
    & $\mathcal{L}_f+\mathcal{L}_r$ & \underline{0.367} & \underline{0.390} & 0.377 & \underline{0.379} & \underline{0.271} & \underline{0.312} \\
    & Sobolev Loss & \textbf{0.366} & \textbf{0.390} & \underline{0.374} & \textbf{0.377} & \textbf{0.271} & \textbf{0.312} \\
    \bottomrule
  \end{tabular}}
  \caption{Ablation study across five backbone models. Results are averaged over horizons $L\in\{96,192,336,720\}$. Lower values are better.}
  \label{tab:ablation-results}
  \vspace{-8pt}
\end{table}

\begin{table*}[t]
\centering
\resizebox{\textwidth}{!}{%
  \begin{tabular}{c|c|cc|cc|cc|cc|cc|cc}
    \toprule
    \multicolumn{2}{c|}{Model} & \multicolumn{6}{c|}{DLinear} & \multicolumn{6}{c}{iTransformer} \\
    \midrule
    \multicolumn{2}{c|}{Metric} & \multicolumn{2}{c|}{TDI} & \multicolumn{2}{c|}{PCC} & \multicolumn{2}{c|}{DAcc} & \multicolumn{2}{c|}{TDI} & \multicolumn{2}{c|}{PCC} & \multicolumn{2}{c}{DAcc} \\
    \midrule
    \multicolumn{2}{c|}{Loss} & MSE & Sobolev & MSE & Sobolev & MSE & Sobolev & MSE & Sobolev & MSE & Sobolev & MSE & Sobolev \\
    \midrule
    ETTh2 & 96 & 9.698 & \textbf{6.029} & 0.324 & \textbf{0.368} & 0.408 & \textbf{0.427} & 5.658 & \textbf{5.148} & 0.347 & \textbf{0.382} & 0.393 & \textbf{0.407} \\
     & 192 & 26.646 & \textbf{16.712} & 0.296 & \textbf{0.338} & 0.409 & \textbf{0.426} & 14.273 & \textbf{13.540} & 0.311 & \textbf{0.347} & 0.389 & \textbf{0.403} \\
     & 336 & 59.992 & \textbf{37.059} & 0.267 & \textbf{0.306} & 0.403 & \textbf{0.422} & 26.569 & \textbf{24.358} & 0.286 & \textbf{0.320} & 0.386 & \textbf{0.407} \\
     & 720 & 176.499 & \textbf{106.420} & 0.228 & \textbf{0.245} & \textbf{0.402} & 0.398 & 51.611 & \textbf{44.687} & 0.245 & \textbf{0.279} & 0.385 & \textbf{0.412} \\
    \cmidrule{2-14}
     & Avg & 68.209 & \textbf{41.555} & 0.279 & \textbf{0.314} & 0.405 & \textbf{0.418} & 24.528 & \textbf{21.933} & 0.297 & \textbf{0.332} & 0.388 & \textbf{0.407} \\
    \midrule
    ETTm1 & 96 & 6.639 & \textbf{5.531} & 0.593 & \textbf{0.598} & 0.519 & \textbf{0.523} & 6.043 & \textbf{5.327} & 0.581 & \textbf{0.603} & 0.483 & \textbf{0.491} \\
     & 192 & 9.504 & \textbf{7.600} & 0.563 & \textbf{0.567} & 0.519 & \textbf{0.523} & 8.029 & \textbf{7.274} & 0.558 & \textbf{0.567} & 0.482 & \textbf{0.490} \\
     & 336 & 15.053 & \textbf{11.897} & 0.531 & \textbf{0.535} & 0.516 & \textbf{0.521} & 11.757 & \textbf{10.894} & 0.530 & \textbf{0.539} & 0.480 & \textbf{0.489} \\
     & 720 & 37.767 & \textbf{29.197} & 0.490 & \textbf{0.494} & 0.511 & \textbf{0.515} & 23.297 & \textbf{21.269} & 0.489 & \textbf{0.495} & 0.477 & \textbf{0.488} \\
    \cmidrule{2-14}
     & Avg & 17.241 & \textbf{13.556} & 0.544 & \textbf{0.549} & 0.516 & \textbf{0.521} & 12.281 & \textbf{11.191} & 0.540 & \textbf{0.551} & 0.481 & \textbf{0.489} \\
    \bottomrule
  \end{tabular}}
  \caption{Local trend and shape-aware metrics on two ETT datasets. TDI is lower-is-better; PCC and directional accuracy (DAcc) are higher-is-better. Each metric compares the MSE baseline with Sobolev Loss for DLinear and iTransformer across horizons.}
  \label{tab:local-trend-metrics}
  \vspace{-8pt}
\end{table*}
\section{Experiments}

\subsection{Experimental Settings}

\paragraph{Datasets.} We evaluate Sobolev Loss on seven widely used long-term forecasting benchmarks, including Electricity, Weather, Traffic, and four ETT datasets (ETTh1, ETTh2, ETTm1, and ETTm2). All datasets follow the standard training, validation and test sets splits used in previous works. Detailed statistics are provided in Appendix B.

\paragraph{Backbones.} To demonstrate the general applicability of the proposed loss, we evaluate it on seven deep forecasting backbones spanning different model families: Autoformer \cite{autoformer}, DLinear \cite{Dlinear}, PatchTST \cite{patchtst}, iTransformer \cite{iTransformer}, TimesNet \cite{Timesnet}, CycleNet \cite{cyclenet}, and TQNet \cite{TQNet}. We additionally evaluate four TSFMs: CALF \cite{calf}, UniTS \cite{units},
TTM \cite{TTM}, and GPT4TS \cite{gpt4ts}. Detailed information is provided in Appendix C.

\paragraph{Implementation Details.}
We use MSE and MAE as evaluation metrics and consider four forecasting horizons $L\in\{96,192,336,720\}$.
Experiments are conducted using TSLib \cite{tslib} and TSFM-Bench \cite{tsfm-bench} with their official implementations. 
When applying Sobolev Loss, we retain the original model settings and tune only the loss weights $\alpha$ and $m$.
Experiments on deep forecasting models are conducted on an NVIDIA L20 GPU, and TSFM experiments on an NVIDIA A800 80GB GPU.

\subsection{Forecasting Performance}
\noindent\textbf{Deep forecasting backbones.}
Table~\ref{tab:main-results} compares models trained with the standard MSE objective and their Sobolev Loss counterparts across five forecasting backbones, seven datasets, and four forecasting horizons.
Sobolev Loss yields broad improvements across the evaluated settings. 
In particular, it reduces the average MSE and MAE of Autoformer by 19.9\% and 14.4\%, respectively, while the corresponding reductions for DLinear are 9.3\% and 8.8\%.
Improvements are also observed for PatchTST, iTransformer, and TQNet, although the margins are generally smaller for these stronger baselines.
Overall, Sobolev Loss improves MSE in 117 of the 140 settings and MAE in 139 of the 140 settings, demonstrating broad effectiveness across architectures, datasets, and forecasting horizons. Additional results on TimesNet and CycleNet are provided in Appendix D, further extending the architectural coverage.

\noindent\textbf{Few-shot adaptation of TSFMs.}
We further evaluate Sobolev Loss on TSFMs under
5\% few-shot fine-tuning, applying the proposed objective only during
fine-tuning. These include the LLM-based forecasters CALF~\cite{calf} and
GPT4TS~\cite{gpt4ts}, and the time-series pretrained models TTM~\cite{TTM} and
UniTS~\cite{units}. As shown in Table~\ref{tab:tsfm-results}, Sobolev Loss
improves MSE and MAE in 84 and 105 of the 112 settings, showing its effectiveness
for adapting pretrained forecasters with limited data. Full results across all
models, datasets, and forecasting horizons are provided in Appendix E.

\subsection{Comparison with Other Loss Functions}

We evaluate the proposed Sobolev Loss against advanced loss functions. 
TILDE-Q is selected due to its shape-aware supervision objective, while DBLoss is included because its final objective adopts a similarly structured weighted combination of component losses. 
The results are shown in Table~\ref{tab:loss-comparison}. Sobolev Loss achieves the lowest MSE and MAE in most cases across various datasets and forecasting horizons.
Additional comparisons with DTSN \cite{DTSN} and results on more datasets are provided in Appendix F.


\subsection{Ablation Study}

To examine the contribution of each component, we conduct ablation studies on
ETTh2, ETTm1, and ETTm2 using five backbones, with results averaged over four
forecasting horizons. Table~\ref{tab:ablation-results} compares four objectives: the original MSE, MSE combined with Differential Loss ($\mathrm{MSE}+\mathcal{L}_d$),
Reconstruction Function Loss combined with Residual Loss
($\mathcal{L}_f+\mathcal{L}_r$), and the complete Sobolev Loss
($\mathcal{L}_f+\mathcal{L}_d+\mathcal{L}_r$). Additional results are provided
in Appendix G.

The two intermediate variants isolate complementary aspects of the proposed objective.
$\mathrm{MSE}+\mathcal{L}_d$ evaluates whether differential supervision alone
is sufficient without explicitly separating the reconstructed and residual
components, whereas $\mathcal{L}_f+\mathcal{L}_r$ evaluates the
function--residual separation without local-dynamics supervision. Both variants
generally improve upon MSE but remain inferior to the complete objective. The
full Sobolev Loss achieves the best overall performance across most backbones and datasets, indicating that
function--residual separation and differential supervision provide
complementary benefits.
\begin{figure}[!t]
\centering
\includegraphics[width=\columnwidth]{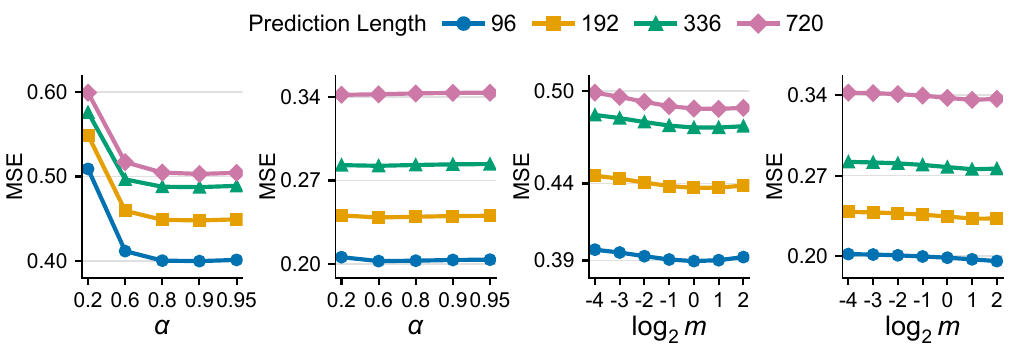}
\par\vspace{-0.5em}
\makebox[\columnwidth][c]{%
  \begin{minipage}[t]{0.24\columnwidth}\centering\scriptsize\strut (a) ETTh1
  \end{minipage}\hfill
  \begin{minipage}[t]{0.24\columnwidth}\centering\scriptsize\strut (b) Weather
  \end{minipage}\hfill
  \begin{minipage}[t]{0.24\columnwidth}\centering\scriptsize\strut (c) ETTh1
  \end{minipage}\hfill
  \begin{minipage}[t]{0.24\columnwidth}\centering\scriptsize\strut (d) Weather
  \end{minipage}%
}
\par\vspace{-0.8em}
\captionof{figure}{The impact of the hyperparameters $\alpha$ (a--b) and $m$ (c--d) on DLinear. $m=2^k$ for $k\in\{-4,-3,\ldots,2\}$.}
\label{fig:dlinear-hyperparameter-sensitivity}
\par\vspace{0.5em}
\includegraphics[width=\columnwidth]{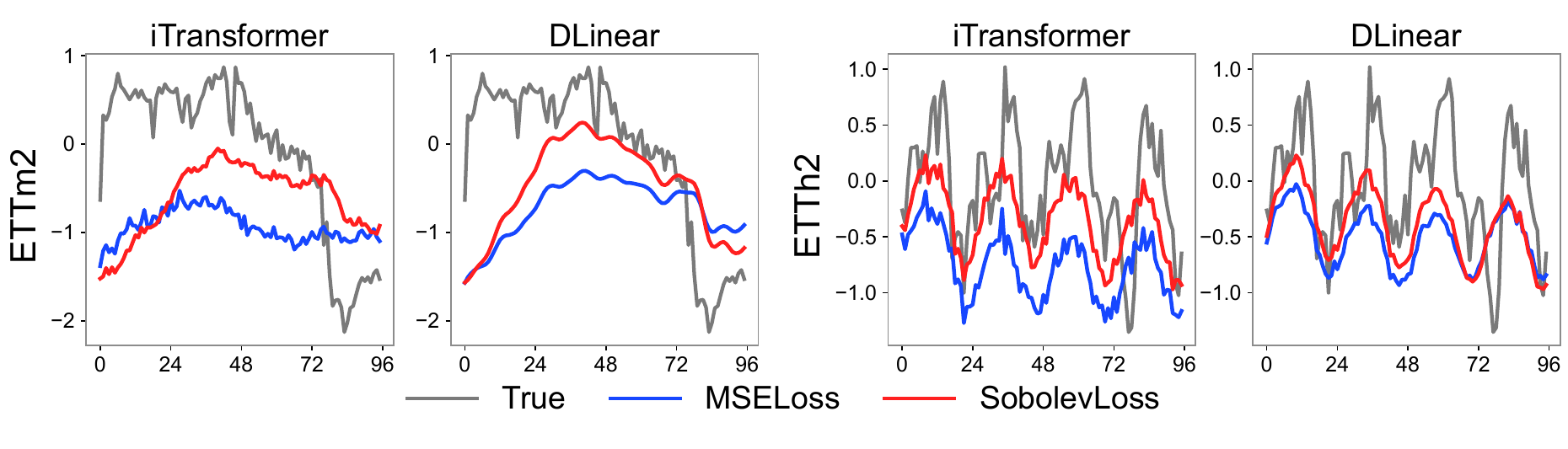}
\par\vspace{-0.8em}
\captionof{figure}{Forecasts on ETTm2 and ETTh2 with a forecasting horizon of 96 using iTransformer and DLinear.
Sobolev Loss better preserves target curvature and turning behavior.}
\label{fig:forecasting-visualization}
\par\vspace{-8pt}
\end{figure}

\subsection{Hyperparameter Sensitivity}

Our method introduces two key hyperparameters: $\alpha$ balances reconstruction-related supervision against Residual Loss, while $m$ controls the strength of Differential Loss relative to Reconstruction Function Loss. As shown in
Figure~\ref{fig:dlinear-hyperparameter-sensitivity}, performance changes smoothly over the tested ranges: increasing $\alpha$ usually produces clear gains followed by a broad plateau, while $m$ exhibits either gradual improvement or a shallow optimum. 
Sobolev Loss therefore benefits from dataset-specific tuning but remains stable around the selected values. 
Additional results are provided in Appendix~H.

\subsection{Temporal Fidelity Analysis}
Standard metrics such as MSE and MAE mainly quantify numerical
discrepancies and do not fully characterize whether forecasts preserve the
temporal evolution of the target sequence. We therefore complement them with
three temporal-fidelity metrics. Temporal Distortion Index (TDI)
\cite{TDI} measures temporal misalignment along the optimal DTW path,
Pearson correlation coefficient (PCC) \cite{PCC} captures agreement in the
overall trajectory, and directional accuracy (DAcc) \cite{DAcc} evaluates
consistency in the directions of consecutive changes. 
As shown in Table~\ref{tab:local-trend-metrics}, Sobolev Loss
improves all three metrics in nearly all evaluated settings. These results demonstrate that the
improvements in forecasting accuracy are accompanied by more faithful
temporal dynamics.

Figure~\ref{fig:forecasting-visualization} provides complementary qualitative
evidence. Compared with the corresponding baseline, forecasts trained with
Sobolev Loss more closely follow the target's curvature, turning behavior,
and local rising and falling patterns. This visual agreement is consistent
with the quantitative improvements in TDI, PCC, and DAcc. Metric definitions
and additional results are provided in Appendix~I, with more forecasting
visualizations in Appendix~J.

\section{Conclusion}
We presented Sobolev Loss, a function-level supervision framework for time series forecasting. 
Rather than defining all supervision on noisy discrete observations, it applies a differentiable reconstruction operator to predictions and targets and aligns
reconstructed values and analytic derivatives.
Reconstruction Function Loss provides value alignment, Differential Loss constrains local dynamics, and Residual Loss preserves information outside the reconstructed representation. 
Variable-specific bandwidths are determined offline from residual diagnostics, while the backbone and inference
procedure remain unchanged. 
Experiments across backbones, datasets, and forecasting horizons demonstrate improvements in forecasting accuracy and temporal fidelity.
The current formulation uses first-order differential supervision and requires validation-based selection of loss weights, whose preferred values vary across datasets.
Since the differentiable reconstruction supports
derivatives of arbitrary order, future work will explore higher-order differential constraints, adaptive weighting strategies, and alternative differentiable reconstruction operators to improve flexibility and reduce tuning across diverse forecasting settings.

\bibliography{aaai2027}

\end{document}


\appendix
\section*{Appendix}
\section{Theoretical Properties}
\label{app:proofs}

This section provides the three theoretical arguments referenced in the
main paper. The first concerns analytic Gaussian differentiation, the
second concerns the three raw loss components, and the third concerns the
residual diagnostic used for bandwidth selection. Unless stated otherwise,
the derivations use one sample and one variable. The implemented batched
multivariate operators apply the same argument independently to every
sample--variable pair and then average the corresponding losses.

\subsection{Analytic Gaussian Differentiation and Frequency Attenuation}
\label{app:stable-differentiation}

For $h>0$ and $y=(y_1,\ldots,y_L)^\top$, define
\begin{equation}
\begin{aligned}
  k_j(t;h)
  &:=\exp\left(-\frac{(t-j)^2}{2h^2}\right),\\
  w_j(t;h)
  &:=\frac{k_j(t;h)}{\sum_{r=1}^{L}k_r(t;h)},\\
  f_h(t;y)
  &:=\sum_{j=1}^{L}w_j(t;h)y_j.
\end{aligned}
\end{equation}
The denominator is positive, so $w_j(\cdot;h)$ and $f_h(\cdot;y)$ are
infinitely differentiable.

\noindent
\textbf{Proposition 1 (Exact derivative and finite-operator bound).}
Let
\begin{equation}
  a_j(t;h):=\frac{j-t}{h^2},
  \qquad
  \bar a(t;h):=\sum_{r=1}^{L}w_r(t;h)a_r(t;h).
\end{equation}
Then
\begin{equation}
  \frac{\partial w_j(t;h)}{\partial t}
  =w_j(t;h)\bigl(a_j(t;h)-\bar a(t;h)\bigr),
  \label{eq:app-weight-derivative}
\end{equation}
and
\begin{equation}
  \frac{\partial f_h(t;y)}{\partial t}
  =\sum_{j=1}^{L}w_j(t;h)
  \bigl(a_j(t;h)-\bar a(t;h)\bigr)y_j.
  \label{eq:app-function-derivative}
\end{equation}
At the sampled positions, let $W_1(h)$ be the matrix defined by
Eq.~\eqref{eq:app-weight-derivative}. It satisfies
\begin{equation}
  \|W_1(h)\|_{\infty}
  \leq\frac{L-1}{2h^2},
  \qquad
  \|W_1(h)\|_{F}
  \leq\frac{\sqrt L(L-1)}{2h^2}.
  \label{eq:app-finite-operator-bound}
\end{equation}
Consequently, if a zero-mean perturbation $\varepsilon$ has covariance
$\Sigma$, then
\begin{align}
  \mathbb E\|W_1(h)\varepsilon\|_2^2
  &=\operatorname{tr}
    \bigl(W_1(h)\Sigma W_1(h)^\top\bigr)
    \label{eq:app-noise-exact}\\
  &\leq\lambda_{\max}(\Sigma)
    \frac{L(L-1)^2}{4h^4}.
    \label{eq:app-noise-bound}
\end{align}

\noindent
\textit{Proof.}
Let $S(t;h)=\sum_{r=1}^{L}k_r(t;h)$. Because
$\partial_tk_j=a_jk_j$ and $\partial_tS=S\bar a$, the quotient rule
gives Eq.~\eqref{eq:app-weight-derivative}; differentiating $f_h$ term by
term gives Eq.~\eqref{eq:app-function-derivative}.

Fix a sampled position $t=i$ and view $a_j(i;h)$ as the values of a
random variable $A_i$ with probabilities $w_j(i;h)$. The absolute row
sum of $W_1(h)$ is
\begin{equation}
  \sum_{j=1}^{L}|[W_1(h)]_{i,j}|
  =\mathbb E|A_i-\mathbb EA_i|.
\end{equation}
The range of $A_i$ has length $(L-1)/h^2$. If a random variable $A$ is
supported on $[m,M]$, then
\begin{equation}
  \mathbb E|A-\mathbb EA|
  \leq\sqrt{\operatorname{Var}(A)}
  \leq\frac{M-m}{2}.
\end{equation}
The first inequality is Cauchy--Schwarz. For the second, the pointwise
inequality $(A-m)(M-A)\geq0$ gives
$\operatorname{Var}(A)\leq(M-\mathbb EA)(\mathbb EA-m)$, whose maximum
is $(M-m)^2/4$. This proves the induced infinity-norm bound. Each row
also satisfies $\|r_i\|_2\leq\|r_i\|_1$, so summing over the $L$ rows
gives the Frobenius-norm bound. Equation~\eqref{eq:app-noise-exact} is the
standard covariance identity, and
\begin{equation}
  \operatorname{tr}(W_1\Sigma W_1^\top)
  \leq\lambda_{\max}(\Sigma)\|W_1\|_F^2
\end{equation}
gives Eq.~\eqref{eq:app-noise-bound}.
\hfill$\square$

Here $\|\cdot\|_\infty$ is the induced matrix infinity norm. The preceding
bound applies directly to the finite, boundary-normalized operator used in
training. Because this operator is not translation invariant, it does not in
general admit a scalar Fourier multiplier. We therefore characterize it by
the finite-dimensional bounds above and use the translation-invariant
Gaussian convolution analogue for the standard frequency interpretation:
\begin{equation}
  \widetilde{\mathcal D}_h x
  :=\frac{\mathrm d}{\mathrm dt}(g_h*x),
  \qquad
  g_h(t):=\frac{1}{\sqrt{2\pi}h}
  \exp\left(-\frac{t^2}{2h^2}\right).
\end{equation}
The Fourier multiplier of this operator is
\begin{equation}
  \widehat{\widetilde{\mathcal D}_h x}(\omega)
  =i\omega\exp\left(-\frac{h^2\omega^2}{2}\right)
  \widehat{x}(\omega).
  \label{eq:app-frequency-response}
\end{equation}
For $u\geq0$, differentiating
$u\exp(-h^2u^2/2)$ shows that its maximum occurs at $u=1/h$.
Therefore,
\begin{equation}
\begin{aligned}
  \sup_{\omega\in\mathbb R}
  |\omega|\exp\left(-\frac{h^2\omega^2}{2}\right)
  &=\frac{1}{h\sqrt e},\\
  \|\widetilde{\mathcal D}_h x\|_2
  &\leq\frac{1}{h\sqrt e}\|x\|_2,
\end{aligned}
\label{eq:app-frequency-bound}
\end{equation}
and its response converges to zero as $|\omega|\to\infty$. By contrast,
a forward difference with step $\delta$ has magnitude response
\begin{equation}
  |H_{\Delta}(\omega)|
  =\frac{2}{\delta}
  \left|\sin\left(\frac{\omega\delta}{2}\right)\right|,
\end{equation}
which has no Gaussian high-frequency attenuation. Thus the convolution
analogue explains the high-frequency suppression stated in the main
paper, while Proposition 1 separately bounds the exact finite operator.
The latter bound is conservative and does not claim that its operator norm
is smaller than that of every finite-difference scheme for every $h$.

\subsection{Properties of Function, Differential, and Residual Supervision}
\label{app:function-residual-control}

\paragraph{First-order interpretation.}
For a target $y$ and prediction $\hat y$, define
\begin{equation}
  g_h(t)
  :=f_h(t;\hat y)-f_h(t;y)
  =f_h(t;\hat y-y).
  \label{eq:app-reconstructed-error}
\end{equation}
Because the normalized Gaussian weights are infinitely differentiable,
$g_h\in C^\infty([1,L])\subset W^{1,1}([1,L])$.

\noindent
\textbf{Proposition 2 (Continuous first-order Sobolev-type control).}
Let $I=[1,L]$ with $L>1$. For every $g\in W^{1,1}(I)$,
\begin{equation}
  \|g\|_{L^\infty(I)}
  \leq\frac{1}{L-1}\|g\|_{L^1(I)}
  +\|g'\|_{L^1(I)}.
  \label{eq:app-sobolev-control}
\end{equation}
Moreover, for all $s,t\in I$,
\begin{equation}
  |g(t)-g(s)|
  \leq\int_{\min(s,t)}^{\max(s,t)}|g'(u)|\,\mathrm du.
  \label{eq:app-local-control}
\end{equation}

\noindent
\textit{Proof.}
Absolute continuity gives Eq.~\eqref{eq:app-local-control}. Let
$\bar g=(L-1)^{-1}\int_Ig(s)\,\mathrm ds$. Then
\begin{align}
  |g(t)|
  &\leq|\bar g|+|g(t)-\bar g| \nonumber\\
  &\leq\frac{1}{L-1}\|g\|_{L^1(I)}
  +\frac{1}{L-1}\int_I|g(t)-g(s)|\,\mathrm ds \nonumber\\
  &\leq\frac{1}{L-1}\|g\|_{L^1(I)}
  +\|g'\|_{L^1(I)}.
\end{align}
Taking the supremum over $t$ proves
Eq.~\eqref{eq:app-sobolev-control}.
\hfill$\square$

For one sample and variable, the raw function and differential terms are
\begin{equation}
  \ell_{f,h}^{\mathrm{raw}}
  =\frac{1}{L}\sum_{i=1}^{L}|g_h(i)|,
  \qquad
  \ell_{d,h}^{\mathrm{raw}}
  =\frac{1}{L}\sum_{i=1}^{L}|g_h'(i)|.
\end{equation}
They are the grid-sampled counterparts of the two continuous quantities
in Proposition 2. Accordingly, Reconstruction Function Loss measures
reconstructed value disagreement, and Differential Loss measures the
first-order variation of that disagreement. This gives the objective a
sampled first-order Sobolev-type interpretation; it does not identify the
finite sum with a continuous Sobolev norm or claim optimization in a fully
specified Sobolev space.

\paragraph{Function--residual completeness.}
Let
\begin{equation}
  E:=\hat Y-Y\in\mathbb R^{B\times L\times C},
  \qquad N:=BLC.
\end{equation}

\noindent
\textbf{Proposition 3 (Total-error control).}
For the fixed linear operators $F_h$ and $R_h=I-F_h$,
\begin{equation}
  E=F_h(E)+R_h(E),
  \label{eq:app-exact-decomposition}
\end{equation}
and the raw component losses satisfy
\begin{equation}
  \|\hat Y-Y\|_F
  \leq N\mathcal L_f^{\mathrm{raw}}
  +\sqrt{N\mathcal L_r^{\mathrm{raw}}}.
  \label{eq:app-loss-control}
\end{equation}

\noindent
\textit{Proof.}
The first identity follows directly from $R_h=I-F_h$. Hence,
\begin{align}
  \|E\|_F
  &\leq\|F_h(E)\|_F+\|R_h(E)\|_F \nonumber\\
  &\leq\|F_h(E)\|_1+\|R_h(E)\|_F.
\end{align}
By the definitions in the main paper,
\begin{equation}
  \|F_h(E)\|_1=N\mathcal L_f^{\mathrm{raw}},
  \qquad
  \|R_h(E)\|_F
  =\sqrt{N\mathcal L_r^{\mathrm{raw}}},
\end{equation}
which proves Eq.~\eqref{eq:app-loss-control}.
\hfill$\square$

Thus, zero raw Reconstruction Function Loss and zero raw Residual Loss
imply $\hat Y=Y$. This conclusion does not require $F_h$ to be an
orthogonal projection or an idempotent operator. Differential Loss adds a
first-order constraint within the reconstructed component rather than
being required for the exact decomposition.

\paragraph{Population target of Residual Loss.}
Assume
\begin{equation}
  Y=s(X)+\eta,
  \qquad
  \mathbb E[\eta\mid X]=0,
  \label{eq:app-signal-noise}
\end{equation}
where $s(X)=\mathbb E[Y\mid X]$ is the conditionally predictable
component. Assume $\mathbb E\|Y\|_F^2<\infty$. Treat $h$ and hence $R_h$ as
fixed; equivalently, condition on the bandwidth-calibration data and evaluate
the population risk on an independent draw.

\noindent
\textbf{Proposition 4 (Population target of residual supervision).}
For any measurable forecast $u(X)$ with finite second moment,
\begin{align}
  &\mathbb E\|R_h(Y)-R_h(u(X))\|_F^2 \nonumber\\
  &\quad=\mathbb E\|R_h(s(X))-R_h(u(X))\|_F^2
  +\mathbb E\|R_h(\eta)\|_F^2.
  \label{eq:app-residual-risk}
\end{align}
Consequently, the population risk is minimized by every forecast
satisfying
\begin{equation}
  R_h(u(X))=R_h(s(X))
  \quad\text{almost surely}.
  \label{eq:app-residual-target}
\end{equation}
In particular, $u(X)=s(X)$ is a minimizer. If $R_h(s(X))=0$, the
population-optimal residual prediction is zero.

\noindent
\textit{Proof.}
Linearity gives
\begin{equation}
  R_h(Y)-R_h(u(X))
  =R_h(s(X)-u(X))+R_h(\eta).
\end{equation}
The cross term in the squared norm has expectation zero because
\begin{equation}
  \mathbb E[R_h(\eta)\mid X]
  =R_h(\mathbb E[\eta\mid X])=0.
\end{equation}
Expanding the square therefore gives
Eq.~\eqref{eq:app-residual-risk}. The second term is independent of $u$,
and the first is nonnegative and vanishes exactly under
Eq.~\eqref{eq:app-residual-target}.
\hfill$\square$

Proposition 4 directly matches the implemented raw Residual Loss,
whose prediction is $R_h(\hat Y)$. It states that conditionally zero-mean
perturbations contribute irreducible population risk but are not part of
the population-optimal residual prediction. It does not rule out
finite-sample overfitting or assert that every residual is random noise.

\subsection{Residual Dependence and Bandwidth Selection}
\label{app:bandwidth-rationale}

For training window $n$ of length $T$, let
$\widehat\rho_{n,h,c}(\ell)$ denote the sample autocorrelation at lag
$\ell$ of the residual for variable $c$ under candidate bandwidth $h$.
Let $N_{\mathrm{win}}$ be the number of training windows.
Assume $K<T$ and that each evaluated residual has positive sample
variance, so the autocorrelations and Ljung--Box statistics are defined.
Candidates producing degenerate residuals must be excluded or treated as
invalid by the implementation. Define
\begin{align}
  Q_{n,k}(h,c)
  &:=T(T+2)\sum_{\ell=1}^{k}
  \frac{\widehat\rho_{n,h,c}(\ell)^2}{T-\ell},
  \label{eq:app-ljung-box}\\
  p_{n,k}(h,c)
  &:=1-F_{\chi_k^2}\bigl(Q_{n,k}(h,c)\bigr).
\end{align}
The score used in the main paper can be written as
\begin{equation}
\begin{aligned}
  Z_n(h,c)
  &:=-\sum_{k=1}^{K}
  \log\bigl(p_{n,k}(h,c)+\epsilon\bigr),\\
  q(h,c)
  &:=\frac{1}{N_{\mathrm{win}}}
  \sum_{n=1}^{N_{\mathrm{win}}}Z_n(h,c).
\end{aligned}
  \label{eq:app-bandwidth-score}
\end{equation}

\noindent
\textbf{Proposition 5 (Residual dependence and linear predictability).}
For fixed $n,h,c$, $Z_n(h,c)$ is nondecreasing in each squared sample
autocorrelation $\widehat\rho_{n,h,c}(\ell)^2$. Separately, consider a
zero-mean weakly stationary residual process $\{r_t^{(h)}\}$ with
positive variance. Let
\begin{equation}
  \boldsymbol\rho_h
  :=\bigl(\rho_h(1),\ldots,\rho_h(K)\bigr)^\top
\end{equation}
and let $C_h$ be the correlation matrix of
$(r_{t-1}^{(h)},\ldots,r_{t-K}^{(h)})^\top$. If $C_h$ is positive
definite, the proportion of residual variance explained by the optimal
$K$-lag linear predictor is
\begin{equation}
  \Pi_K(h)
  =\boldsymbol\rho_h^\top C_h^{-1}\boldsymbol\rho_h.
  \label{eq:app-linear-predictability}
\end{equation}
If $\lambda_{\min}(C_h)\geq\kappa>0$, then
\begin{equation}
  \Pi_K(h)
  \leq\frac{1}{\kappa}
  \sum_{\ell=1}^{K}\rho_h(\ell)^2.
  \label{eq:app-predictability-bound}
\end{equation}

\noindent
\textit{Proof.}
Each $Q_{n,k}(h,c)$ is a positive weighted sum of squared sample
autocorrelations. Because the chi-squared cumulative distribution
function is nondecreasing, $p_{n,k}(h,c)$ is nonincreasing in every
included squared autocorrelation. Hence
$-\log(p_{n,k}(h,c)+\epsilon)$ is nondecreasing, and summing over $k$
proves the first statement.

For the population statement, normalize the residual and its lag vector
to unit marginal variance. The covariance vector between the current
residual and its $K$ lags is $\boldsymbol\rho_h$, while the covariance
matrix of the lag vector is $C_h$. The normal equations give coefficient
vector $C_h^{-1}\boldsymbol\rho_h$; substituting it into the explained
variance gives Eq.~\eqref{eq:app-linear-predictability}. Finally,
\begin{equation}
\begin{aligned}
  \boldsymbol\rho_h^\top C_h^{-1}\boldsymbol\rho_h
  &\leq\lambda_{\max}(C_h^{-1})
  \|\boldsymbol\rho_h\|_2^2\\
  &\leq\frac{1}{\kappa}\|\boldsymbol\rho_h\|_2^2,
\end{aligned}
\end{equation}
which proves Eq.~\eqref{eq:app-predictability-bound}.
\hfill$\square$

Proposition 5 supplies two precise connections. The adopted sample score
penalizes evidence of finite-lag residual autocorrelation, and population
autocorrelations determine an upper bound on finite-lag linear
predictability under the stated conditioning assumption. Thus the score
is a training-only sample proxy aligned with the goal described in the
main paper. The proposition does not state that minimizing $q(h,c)$
minimizes population predictability, establishes independence, removes
nonlinear or cross-variable dependence, or minimizes forecasting error.

\section{Datasets and Evaluation Protocol}
\label{app:datasets}

We evaluate on seven public long-term forecasting benchmarks spanning energy,
transportation, and meteorology. Their statistics are summarized in Table~\ref{tab:appendix-datasets}. 
\begin{itemize}
\item \textbf{ETT} (Electricity Transformer Temperature, 4 subsets): The ETT dataset contains seven features of electricity transformer data collected from two separate counties between July 2016 and July 2018. These datasets vary in granularity, with ``h'' indicating hourly data and ``m'' indicating 15-minute intervals. The suffixes ``1'' and ``2'' refer to two different regions from which the datasets originated.
\item \textbf{Weather}: The Weather dataset includes 21 meteorological factors recorded every 10 minutes in 2020 at the weather station of the Max Planck Institute for Biogeochemistry.
\item \textbf{Electricity}: The Electricity dataset contains hourly electricity consumption data collected from 321 clients between 2012 and 2014.
\item \textbf{Traffic}: The Traffic dataset contains road occupancy rates measured by 862 sensors on freeways in the San Francisco Bay Area from 2015 to 2016, recorded hourly.
\end{itemize}

\begin{table}[t]
\centering
\caption{Statistics of the seven datasets used in the experiments. Frequency denotes the sampling interval between consecutive time points.}
\label{tab:appendix-datasets}
\begin{tabular}{c|ccc}
\toprule
Dataset & Features & Timesteps & Frequency \\
\midrule
ETTh1 & 7 & 14,400 & 1 hour \\
ETTh2 & 7 & 14,400 & 1 hour \\
ETTm1 & 7 & 57,600 & 15 mins \\
ETTm2 & 7 & 57,600 & 15 mins \\
Electricity & 321 & 26,304 & 1 hour \\
Traffic & 862 & 17,544 & 1 hour \\
Weather & 21 & 52,696 & 10 mins \\
\bottomrule
\end{tabular}
\end{table}

We follow the public TSLib protocol. The ETT subsets use the standard chronological 12/4/4-month training/validation/test ranges, whereas
Electricity, Traffic, and Weather use chronological 7:1:2 splits. A standard scaler is fitted only to the training
range and then applied to validation and test data. Reported MSE and MAE are computed on the normalized benchmark outputs following the same evaluation path for the baseline and Sobolev Loss.

\section{Forecasting Backbones}
\label{app:backbones}

\paragraph{Deep forecasting backbones.}
We evaluated seven deep-provisioning models that span complementary forecasting designs.
\begin{itemize}
  \item \textbf{Autoformer} progressively decomposes time series and uses an
  Auto-Correlation mechanism to capture periodic dependencies at the
  sub-series level.

  \item \textbf{DLinear} decomposes each input into trend and remainder
  components, forecasts them with separate linear layers, and sums their
  predictions.

  \item \textbf{PatchTST} partitions each variable history into patches and
  applies a channel-independent Transformer to the resulting patch tokens.

  \item \textbf{iTransformer} embeds the complete history of each variable as
  a variate token and applies self-attention across variables to capture
  cross-variable dependencies.

  \item \textbf{TimesNet} transforms one-dimensional sequences into
  period-aligned two-dimensional representations and models their intra- and
  inter-period variations using two-dimensional kernels.

  \item \textbf{CycleNet} represents recurring periodic patterns with
  learnable recurrent cycles and forecasts the remaining residual component
  using a lightweight backbone.

  \item \textbf{TQNet} uses periodically shifted learnable temporal queries to
  capture global inter-variable patterns while deriving keys and values from
  the input to retain sample-specific correlations.
\end{itemize}

We use the TSLib implementations of Autoformer, DLinear,
PatchTST, iTransformer, and TimesNet. For CycleNet and TQNet, we integrate
their official implementations into the same TSLib training and evaluation
pipeline.

\paragraph{Time-series foundation models.}
We additionally evaluate four TSFMs covering both LLM-based and
time-series-pretrained forecasting paradigms.
\begin{itemize}
  \item \textbf{CALF} aligns temporal and textual representations during LLM
  fine-tuning through cross-modal matching and feature- and output-level
  consistency constraints.

  \item \textbf{GPT4TS} maps time-series inputs into representations
  compatible with a pretrained GPT-2 backbone and reuses its pretrained
  Transformer blocks for forecasting.

  \item \textbf{TTM} is a compact pretrained time-series model that combines
  a lightweight TSMixer architecture with adaptive patching and
  multi-resolution pretraining for efficient few-shot forecasting.

  \item \textbf{UniTS} uses task tokenization and modified Transformer blocks
  to learn transferable representations shared across predictive and
  generative time-series tasks.
\end{itemize}

We follow the model-specific 5\% few-shot fine-tuning protocols in
TSFM-Bench.

\begin{table}[!t]
\centering
\scriptsize
\setlength{\tabcolsep}{1.8pt}
\caption{Additional forecasting results for TimesNet and CycleNet. The input length is 96, and all four prediction horizons are reported. Lower values are better.}
\label{tab:appendix-additional-backbones}
\resizebox{\columnwidth}{!}{%
\begin{tabular}{c|c|cccc|cccc}
\toprule
\multicolumn{2}{c|}{Model} & \multicolumn{4}{c|}{TimesNet} & \multicolumn{4}{c}{CycleNet} \\
\midrule
\multicolumn{2}{c|}{Loss} & \multicolumn{2}{c}{MSE} & \multicolumn{2}{c|}{Sobolev} & \multicolumn{2}{c}{MSE} & \multicolumn{2}{c}{Sobolev} \\
\midrule
\multicolumn{2}{c|}{Metric} & MSE & MAE & MSE & MAE & MSE & MAE & MSE & MAE \\
\midrule
\multirow{5}{*}{ETTh1} & 96 & \textbf{0.429} & 0.438 & 0.430 & \textbf{0.430} & \textbf{0.375} & 0.395 & 0.376 & \textbf{0.388} \\
 & 192 & 0.466 & 0.458 & \textbf{0.429} & \textbf{0.424} & 0.439 & 0.431 & \textbf{0.431} & \textbf{0.418} \\
 & 336 & 0.497 & 0.472 & \textbf{0.460} & \textbf{0.440} & 0.489 & 0.451 & \textbf{0.472} & \textbf{0.437} \\
 & 720 & 0.525 & 0.501 & \textbf{0.456} & \textbf{0.454} & 0.521 & 0.480 & \textbf{0.492} & \textbf{0.461} \\
\cmidrule{2-10}
 & Avg & 0.479 & 0.467 & \textbf{0.444} & \textbf{0.437} & 0.456 & 0.439 & \textbf{0.443} & \textbf{0.426} \\
\midrule
\multirow{5}{*}{ETTh2} & 96 & 0.321 & 0.364 & \textbf{0.310} & \textbf{0.352} & 0.295 & 0.346 & \textbf{0.281} & \textbf{0.328} \\
 & 192 & 0.398 & 0.407 & \textbf{0.379} & \textbf{0.395} & 0.377 & 0.399 & \textbf{0.355} & \textbf{0.379} \\
 & 336 & 0.457 & 0.455 & \textbf{0.429} & \textbf{0.435} & 0.428 & 0.434 & \textbf{0.406} & \textbf{0.414} \\
 & 720 & 0.471 & 0.473 & \textbf{0.435} & \textbf{0.445} & 0.464 & 0.466 & \textbf{0.415} & \textbf{0.433} \\
\cmidrule{2-10}
 & Avg & 0.412 & 0.425 & \textbf{0.388} & \textbf{0.407} & 0.391 & 0.411 & \textbf{0.364} & \textbf{0.389} \\
\midrule
\multirow{5}{*}{ETTm1} & 96 & 0.339 & 0.379 & \textbf{0.313} & \textbf{0.350} & 0.318 & 0.361 & \textbf{0.302} & \textbf{0.332} \\
 & 192 & 0.407 & 0.410 & \textbf{0.366} & \textbf{0.383} & 0.363 & 0.383 & \textbf{0.354} & \textbf{0.361} \\
 & 336 & 0.418 & 0.424 & \textbf{0.402} & \textbf{0.402} & 0.393 & 0.406 & \textbf{0.387} & \textbf{0.385} \\
 & 720 & 0.496 & 0.464 & \textbf{0.471} & \textbf{0.440} & 0.446 & 0.441 & \textbf{0.444} & \textbf{0.421} \\
\cmidrule{2-10}
 & Avg & 0.415 & 0.419 & \textbf{0.388} & \textbf{0.394} & 0.380 & 0.398 & \textbf{0.372} & \textbf{0.375} \\
\midrule
\multirow{5}{*}{ETTm2} & 96 & 0.191 & 0.269 & \textbf{0.177} & \textbf{0.255} & 0.163 & 0.246 & \textbf{0.161} & \textbf{0.241} \\
 & 192 & 0.250 & 0.306 & \textbf{0.247} & \textbf{0.302} & 0.228 & 0.289 & \textbf{0.225} & \textbf{0.283} \\
 & 336 & 0.323 & 0.351 & \textbf{0.316} & \textbf{0.342} & 0.287 & 0.329 & \textbf{0.286} & \textbf{0.323} \\
 & 720 & 0.435 & 0.413 & \textbf{0.408} & \textbf{0.395} & 0.392 & 0.393 & \textbf{0.382} & \textbf{0.381} \\
\cmidrule{2-10}
 & Avg & 0.300 & 0.335 & \textbf{0.287} & \textbf{0.323} & 0.268 & 0.314 & \textbf{0.263} & \textbf{0.307} \\
\midrule
\multirow{5}{*}{Electricity} & 96 & \textbf{0.168} & 0.272 & 0.168 & \textbf{0.266} & \textbf{0.136} & 0.229 & 0.137 & \textbf{0.226} \\
 & 192 & 0.186 & 0.288 & \textbf{0.181} & \textbf{0.279} & \textbf{0.153} & 0.245 & 0.154 & \textbf{0.241} \\
 & 336 & 0.203 & 0.306 & \textbf{0.186} & \textbf{0.285} & \textbf{0.170} & 0.263 & 0.171 & \textbf{0.258} \\
 & 720 & \textbf{0.227} & \textbf{0.323} & 0.237 & 0.325 & 0.213 & 0.300 & \textbf{0.210} & \textbf{0.292} \\
\cmidrule{2-10}
 & Avg & 0.196 & 0.297 & \textbf{0.193} & \textbf{0.289} & \textbf{0.168} & 0.259 & 0.168 & \textbf{0.254} \\
\midrule
\multirow{5}{*}{Traffic} & 96 & \textbf{0.594} & 0.318 & 0.615 & \textbf{0.312} & 0.459 & 0.298 & \textbf{0.440} & \textbf{0.274} \\
 & 192 & \textbf{0.622} & 0.332 & 0.644 & \textbf{0.327} & 0.456 & 0.294 & \textbf{0.452} & \textbf{0.277} \\
 & 336 & \textbf{0.639} & 0.342 & 0.654 & \textbf{0.333} & 0.471 & 0.299 & \textbf{0.465} & \textbf{0.283} \\
 & 720 & \textbf{0.674} & 0.358 & 0.690 & \textbf{0.349} & 0.502 & 0.315 & \textbf{0.494} & \textbf{0.298} \\
\cmidrule{2-10}
 & Avg & \textbf{0.632} & 0.338 & 0.651 & \textbf{0.330} & 0.472 & 0.302 & \textbf{0.463} & \textbf{0.283} \\
\midrule
\multirow{5}{*}{Weather} & 96 & 0.177 & 0.226 & \textbf{0.171} & \textbf{0.214} & \textbf{0.160} & 0.205 & 0.161 & \textbf{0.198} \\
 & 192 & 0.239 & 0.278 & \textbf{0.228} & \textbf{0.264} & \textbf{0.207} & 0.248 & 0.209 & \textbf{0.242} \\
 & 336 & 0.284 & 0.306 & \textbf{0.278} & \textbf{0.298} & 0.264 & 0.291 & \textbf{0.263} & \textbf{0.281} \\
 & 720 & 0.358 & 0.353 & \textbf{0.357} & \textbf{0.351} & 0.344 & 0.344 & \textbf{0.342} & \textbf{0.335} \\
\cmidrule{2-10}
 & Avg & 0.265 & 0.291 & \textbf{0.258} & \textbf{0.282} & \textbf{0.244} & 0.272 & 0.244 & \textbf{0.264} \\
\bottomrule
\end{tabular}}
\end{table}

\section{Results for TimesNet and CycleNet}
\label{app:additional-backbones}

Table~\ref{tab:appendix-additional-backbones} extends the architectural
evaluation with TimesNet and CycleNet. All seven datasets and four prediction
horizons are reported, following the same evaluation protocol as the main
results. Sobolev Loss consistently improves forecasting performance across
both additional backbones, further demonstrating its effectiveness beyond the
models evaluated in the main paper.

\section{Full Results on TSFMs}
\label{app:full-tsfm-results}

Table~\ref{tab:appendix-full-tsfm} provides the complete results behind the
horizon-averaged comparison in the main paper. The improvements consistently
appear across different types of time-series foundation models, including
LLM-based CALF and GPT4TS as well as time-series-pretrained TTM and UniTS.
These results demonstrate that Sobolev Loss can be effectively applied during
TSFM fine-tuning without modifying the pretrained architectures or inference
procedures.
\begin{table*}[p]
\centering
\scriptsize
\setlength{\tabcolsep}{2.0pt}
\renewcommand{\arraystretch}{0.93}
\caption{Complete 5\% few-shot results for four time-series foundation models. Lower values are better.}
\label{tab:appendix-full-tsfm}
\resizebox{\textwidth}{!}{%
\begin{tabular}{c|c|cccc|cccc|cccc|cccc}
\toprule
\multicolumn{2}{c|}{Model} & \multicolumn{4}{c|}{CALF} & \multicolumn{4}{c|}{GPT4TS} & \multicolumn{4}{c|}{TTM} & \multicolumn{4}{c}{UniTS} \\
\midrule
\multicolumn{2}{c|}{Loss} & \multicolumn{2}{c}{MSE} & \multicolumn{2}{c|}{Sobolev} & \multicolumn{2}{c}{MSE} & \multicolumn{2}{c|}{Sobolev} & \multicolumn{2}{c}{MSE} & \multicolumn{2}{c|}{Sobolev} & \multicolumn{2}{c}{MSE} & \multicolumn{2}{c}{Sobolev} \\
\midrule
\multicolumn{2}{c|}{Metric} & MSE & MAE & MSE & MAE & MSE & MAE & MSE & MAE & MSE & MAE & MSE & MAE & MSE & MAE & MSE & MAE \\
\midrule
\multirow{5}{*}{ETTh1} & 96 & 0.413 & 0.417 & \textbf{0.404} & \textbf{0.410} & \textbf{0.438} & 0.445 & 0.438 & \textbf{0.442} & 0.363 & 0.392 & \textbf{0.362} & \textbf{0.390} & \textbf{0.382} & \textbf{0.394} & 0.387 & 0.395 \\
 & 192 & 0.426 & 0.440 & \textbf{0.421} & \textbf{0.434} & 0.454 & 0.455 & \textbf{0.453} & \textbf{0.452} & 0.393 & 0.411 & \textbf{0.387} & \textbf{0.408} & \textbf{0.431} & \textbf{0.422} & 0.434 & 0.423 \\
 & 336 & 0.443 & 0.454 & \textbf{0.435} & \textbf{0.445} & 0.462 & 0.467 & \textbf{0.456} & \textbf{0.464} & 0.405 & 0.424 & \textbf{0.400} & \textbf{0.421} & 0.476 & 0.444 & \textbf{0.476} & \textbf{0.443} \\
 & 720 & 0.495 & 0.494 & \textbf{0.465} & \textbf{0.478} & 0.509 & 0.511 & \textbf{0.493} & \textbf{0.503} & 0.428 & 0.453 & \textbf{0.422} & \textbf{0.452} & 0.493 & 0.470 & \textbf{0.476} & \textbf{0.462} \\
\cmidrule{2-18}
 & Avg & 0.444 & 0.451 & \textbf{0.431} & \textbf{0.442} & 0.466 & 0.470 & \textbf{0.460} & \textbf{0.466} & 0.397 & 0.420 & \textbf{0.393} & \textbf{0.418} & 0.446 & 0.433 & \textbf{0.443} & \textbf{0.431} \\
\midrule
\multirow{5}{*}{ETTh2} & 96 & 0.297 & 0.357 & \textbf{0.294} & \textbf{0.350} & \textbf{0.322} & 0.377 & 0.324 & \textbf{0.374} & \textbf{0.273} & 0.331 & 0.275 & \textbf{0.330} & 0.308 & 0.347 & \textbf{0.304} & \textbf{0.342} \\
 & 192 & \textbf{0.360} & 0.395 & 0.364 & \textbf{0.392} & 0.363 & 0.402 & \textbf{0.361} & \textbf{0.396} & \textbf{0.336} & \textbf{0.371} & 0.342 & 0.371 & \textbf{0.385} & \textbf{0.397} & 0.396 & 0.402 \\
 & 336 & \textbf{0.387} & \textbf{0.418} & 0.395 & 0.419 & 0.378 & 0.421 & \textbf{0.374} & \textbf{0.414} & \textbf{0.367} & \textbf{0.398} & 0.376 & 0.399 & \textbf{0.424} & \textbf{0.430} & 0.427 & 0.430 \\
 & 720 & 0.416 & 0.449 & \textbf{0.408} & \textbf{0.442} & 0.427 & 0.458 & \textbf{0.408} & \textbf{0.445} & 0.385 & 0.427 & \textbf{0.384} & \textbf{0.421} & 0.431 & 0.444 & \textbf{0.429} & \textbf{0.442} \\
\cmidrule{2-18}
 & Avg & 0.365 & 0.405 & \textbf{0.365} & \textbf{0.401} & 0.372 & 0.414 & \textbf{0.367} & \textbf{0.408} & \textbf{0.340} & 0.382 & 0.344 & \textbf{0.380} & \textbf{0.387} & 0.405 & 0.389 & \textbf{0.404} \\
\midrule
\multirow{5}{*}{ETTm1} & 96 & 0.317 & 0.366 & \textbf{0.297} & \textbf{0.344} & 0.342 & 0.380 & \textbf{0.323} & \textbf{0.363} & 0.302 & 0.346 & \textbf{0.298} & \textbf{0.339} & 0.358 & 0.387 & \textbf{0.346} & \textbf{0.370} \\
 & 192 & 0.346 & 0.380 & \textbf{0.332} & \textbf{0.363} & 0.369 & 0.394 & \textbf{0.352} & \textbf{0.379} & \textbf{0.343} & 0.369 & 0.344 & \textbf{0.365} & 0.393 & 0.401 & \textbf{0.388} & \textbf{0.390} \\
 & 336 & 0.385 & 0.405 & \textbf{0.366} & \textbf{0.387} & 0.393 & 0.406 & \textbf{0.378} & \textbf{0.393} & \textbf{0.367} & 0.382 & 0.369 & \textbf{0.380} & 0.428 & 0.423 & \textbf{0.423} & \textbf{0.413} \\
 & 720 & 0.439 & 0.433 & \textbf{0.426} & \textbf{0.419} & 0.440 & 0.434 & \textbf{0.428} & \textbf{0.421} & \textbf{0.421} & 0.413 & 0.424 & \textbf{0.410} & 0.516 & 0.470 & \textbf{0.501} & \textbf{0.457} \\
\cmidrule{2-18}
 & Avg & 0.372 & 0.396 & \textbf{0.355} & \textbf{0.378} & 0.386 & 0.404 & \textbf{0.370} & \textbf{0.389} & \textbf{0.358} & 0.378 & 0.359 & \textbf{0.374} & 0.424 & 0.420 & \textbf{0.414} & \textbf{0.407} \\
\midrule
\multirow{5}{*}{ETTm2} & 96 & 0.181 & 0.271 & \textbf{0.170} & \textbf{0.257} & 0.190 & 0.280 & \textbf{0.179} & \textbf{0.266} & 0.165 & 0.252 & \textbf{0.163} & \textbf{0.246} & 0.191 & 0.278 & \textbf{0.182} & \textbf{0.260} \\
 & 192 & 0.236 & 0.310 & \textbf{0.229} & \textbf{0.298} & 0.241 & 0.312 & \textbf{0.228} & \textbf{0.297} & \textbf{0.223} & 0.291 & 0.225 & \textbf{0.288} & 0.258 & 0.320 & \textbf{0.250} & \textbf{0.303} \\
 & 336 & 0.295 & 0.348 & \textbf{0.274} & \textbf{0.326} & 0.290 & 0.342 & \textbf{0.277} & \textbf{0.329} & 0.279 & 0.330 & \textbf{0.274} & \textbf{0.322} & 0.325 & 0.365 & \textbf{0.309} & \textbf{0.341} \\
 & 720 & 0.372 & 0.397 & \textbf{0.361} & \textbf{0.381} & 0.374 & 0.394 & \textbf{0.366} & \textbf{0.385} & 0.372 & 0.386 & \textbf{0.363} & \textbf{0.377} & 0.426 & 0.415 & \textbf{0.411} & \textbf{0.400} \\
\cmidrule{2-18}
 & Avg & 0.271 & 0.331 & \textbf{0.259} & \textbf{0.315} & 0.274 & 0.332 & \textbf{0.263} & \textbf{0.319} & 0.260 & 0.315 & \textbf{0.256} & \textbf{0.308} & 0.300 & 0.344 & \textbf{0.288} & \textbf{0.326} \\
\midrule
\multirow{5}{*}{Electricity} & 96 & 0.144 & 0.244 & \textbf{0.141} & \textbf{0.237} & 0.179 & 0.296 & \textbf{0.170} & \textbf{0.278} & \textbf{0.151} & 0.251 & 0.153 & \textbf{0.251} & \textbf{0.193} & 0.276 & 0.198 & \textbf{0.275} \\
 & 192 & 0.160 & 0.258 & \textbf{0.158} & \textbf{0.252} & 0.191 & 0.306 & \textbf{0.182} & \textbf{0.288} & \textbf{0.170} & 0.269 & 0.173 & \textbf{0.268} & \textbf{0.193} & 0.278 & 0.195 & \textbf{0.276} \\
 & 336 & 0.179 & 0.277 & \textbf{0.176} & \textbf{0.270} & 0.209 & 0.321 & \textbf{0.200} & \textbf{0.303} & \textbf{0.187} & 0.286 & 0.189 & \textbf{0.285} & \textbf{0.208} & 0.293 & 0.210 & \textbf{0.292} \\
 & 720 & 0.221 & 0.312 & \textbf{0.217} & \textbf{0.305} & 0.248 & 0.348 & \textbf{0.240} & \textbf{0.333} & \textbf{0.228} & 0.319 & 0.230 & \textbf{0.318} & \textbf{0.251} & 0.327 & 0.253 & \textbf{0.325} \\
\cmidrule{2-18}
 & Avg & 0.176 & 0.273 & \textbf{0.173} & \textbf{0.266} & 0.207 & 0.318 & \textbf{0.198} & \textbf{0.301} & \textbf{0.184} & 0.281 & 0.186 & \textbf{0.280} & \textbf{0.211} & 0.294 & 0.214 & \textbf{0.292} \\
\midrule
\multirow{5}{*}{Traffic} & 96 & 0.417 & 0.305 & \textbf{0.414} & \textbf{0.294} & 0.411 & 0.300 & \textbf{0.409} & \textbf{0.283} & \textbf{0.457} & 0.330 & 0.472 & \textbf{0.323} & 0.466 & 0.311 & \textbf{0.465} & \textbf{0.305} \\
 & 192 & 0.440 & 0.320 & \textbf{0.433} & \textbf{0.307} & 0.422 & 0.304 & \textbf{0.417} & \textbf{0.286} & \textbf{0.475} & 0.335 & 0.496 & \textbf{0.332} & 0.467 & 0.308 & \textbf{0.465} & \textbf{0.302} \\
 & 336 & 0.457 & 0.330 & \textbf{0.451} & \textbf{0.319} & 0.432 & 0.308 & \textbf{0.428} & \textbf{0.291} & \textbf{0.505} & 0.353 & 0.530 & \textbf{0.348} & 0.481 & 0.314 & \textbf{0.480} & \textbf{0.308} \\
 & 720 & 0.494 & 0.353 & \textbf{0.493} & \textbf{0.344} & 0.468 & 0.325 & \textbf{0.464} & \textbf{0.308} & \textbf{0.553} & 0.376 & 0.580 & \textbf{0.369} & \textbf{0.507} & 0.329 & 0.508 & \textbf{0.322} \\
\cmidrule{2-18}
 & Avg & 0.452 & 0.327 & \textbf{0.448} & \textbf{0.316} & 0.433 & 0.309 & \textbf{0.430} & \textbf{0.292} & \textbf{0.497} & 0.348 & 0.519 & \textbf{0.343} & 0.480 & 0.316 & \textbf{0.480} & \textbf{0.309} \\
\midrule
\multirow{5}{*}{Weather} & 96 & 0.163 & 0.216 & \textbf{0.160} & \textbf{0.206} & 0.187 & 0.244 & \textbf{0.178} & \textbf{0.232} & 0.149 & 0.196 & \textbf{0.148} & \textbf{0.192} & 0.194 & 0.230 & \textbf{0.188} & \textbf{0.220} \\
 & 192 & 0.206 & 0.253 & \textbf{0.203} & \textbf{0.246} & 0.225 & 0.274 & \textbf{0.219} & \textbf{0.263} & 0.195 & 0.239 & \textbf{0.194} & \textbf{0.233} & 0.239 & 0.268 & \textbf{0.235} & \textbf{0.262} \\
 & 336 & 0.253 & 0.290 & \textbf{0.250} & \textbf{0.284} & 0.268 & 0.304 & \textbf{0.263} & \textbf{0.294} & 0.246 & 0.279 & \textbf{0.245} & \textbf{0.274} & 0.293 & 0.306 & \textbf{0.290} & \textbf{0.299} \\
 & 720 & 0.322 & 0.339 & \textbf{0.320} & \textbf{0.334} & 0.329 & 0.346 & \textbf{0.326} & \textbf{0.337} & 0.316 & 0.332 & \textbf{0.316} & \textbf{0.327} & 0.365 & 0.354 & \textbf{0.359} & \textbf{0.346} \\
\cmidrule{2-18}
 & Avg & 0.236 & 0.275 & \textbf{0.233} & \textbf{0.268} & 0.252 & 0.292 & \textbf{0.246} & \textbf{0.281} & 0.226 & 0.261 & \textbf{0.226} & \textbf{0.256} & 0.273 & 0.289 & \textbf{0.268} & \textbf{0.282} \\
\bottomrule
\end{tabular}}
\end{table*}

\section{Additional Loss Comparisons}

\label{app:additional-loss-comparisons}
\begin{table}[t]
\centering
\setlength{\tabcolsep}{3.0pt}
\caption{Comparison with reproduced forecasting losses using \textbf{DLinear}. Lower values are better; the best and second-best results are bold and underlined.}
\label{tab:appendix-loss-dlinear}
\resizebox{\columnwidth}{!}{%
\begin{tabular}{c|c|cc|cc|cc}
\toprule
\multicolumn{2}{c|}{Loss} & \multicolumn{2}{c|}{DTSN} & \multicolumn{2}{c|}{DBLoss} & \multicolumn{2}{c}{Sobolev Loss} \\
\midrule
\multicolumn{2}{c|}{Metric} & MSE & MAE & MSE & MAE & MSE & MAE \\
\midrule
\multirow{5}{*}{ETTm1} & 96 & 0.348 & 0.374 & \underline{0.339} & \underline{0.361} & \textbf{0.332} & \textbf{0.351} \\
 & 192 & 0.383 & 0.392 & \underline{0.379} & \underline{0.381} & \textbf{0.376} & \textbf{0.374} \\
 & 336 & 0.416 & 0.415 & \underline{0.409} & \underline{0.402} & \textbf{0.406} & \textbf{0.396} \\
 & 720 & 0.473 & 0.451 & \underline{0.468} & \underline{0.438} & \textbf{0.466} & \textbf{0.434} \\
\cmidrule{2-8}
 & Avg & 0.405 & 0.408 & \underline{0.399} & \underline{0.395} & \textbf{0.395} & \textbf{0.389} \\
\midrule
\multirow{5}{*}{Electricity} & 96 & \underline{0.214} & \underline{0.306} & 0.219 & 0.306 & \textbf{0.212} & \textbf{0.294} \\
 & 192 & \underline{0.214} & \underline{0.309} & 0.218 & 0.309 & \textbf{0.211} & \textbf{0.297} \\
 & 336 & \underline{0.227} & 0.323 & 0.231 & \underline{0.322} & \textbf{0.223} & \textbf{0.310} \\
 & 720 & \underline{0.261} & 0.353 & 0.265 & \underline{0.351} & \textbf{0.257} & \textbf{0.339} \\
\cmidrule{2-8}
 & Avg & \underline{0.229} & 0.323 & 0.233 & \underline{0.322} & \textbf{0.226} & \textbf{0.310} \\
\midrule
\multirow{5}{*}{Weather} & 96 & \textbf{0.196} & 0.257 & 0.202 & \underline{0.247} & \underline{0.197} & \textbf{0.245} \\
 & 192 & \underline{0.236} & 0.294 & 0.237 & \underline{0.279} & \textbf{0.233} & \textbf{0.278} \\
 & 336 & 0.283 & 0.334 & \underline{0.280} & \underline{0.314} & \textbf{0.276} & \textbf{0.314} \\
 & 720 & 0.348 & 0.386 & \underline{0.340} & \textbf{0.359} & \textbf{0.336} & \underline{0.361} \\
\cmidrule{2-8}
 & Avg & 0.266 & 0.318 & \underline{0.265} & \underline{0.300} & \textbf{0.260} & \textbf{0.300} \\
\bottomrule
\end{tabular}}
\end{table}

\begin{table}[t]
\centering
\setlength{\tabcolsep}{3.0pt}
\caption{Comparison with reproduced forecasting losses using \textbf{iTransformer}. Lower values are better; the best and second-best results are bold and underlined.}
\label{tab:appendix-loss-itransformer}
\resizebox{\columnwidth}{!}{%
\begin{tabular}{c|c|cc|cc|cc}
\toprule
\multicolumn{2}{c|}{Loss} & \multicolumn{2}{c|}{DTSN} & \multicolumn{2}{c|}{DBLoss} & \multicolumn{2}{c}{Sobolev Loss} \\
\midrule
\multicolumn{2}{c|}{Metric} & MSE & MAE & MSE & MAE & MSE & MAE \\
\midrule
\multirow{5}{*}{ETTm1} & 96 & 0.344 & 0.377 & \underline{0.332} & \underline{0.359} & \textbf{0.327} & \textbf{0.354} \\
 & 192 & 0.385 & 0.395 & \underline{0.380} & \underline{0.381} & \textbf{0.377} & \textbf{0.379} \\
 & 336 & 0.424 & 0.419 & \underline{0.416} & \underline{0.405} & \textbf{0.412} & \textbf{0.403} \\
 & 720 & 0.494 & 0.457 & \underline{0.485} & \underline{0.444} & \textbf{0.481} & \textbf{0.441} \\
\cmidrule{2-8}
 & Avg & 0.412 & 0.412 & \underline{0.403} & \underline{0.398} & \textbf{0.399} & \textbf{0.394} \\
\midrule
\multirow{5}{*}{Electricity} & 96 & \underline{0.150} & 0.241 & 0.150 & \underline{0.239} & \textbf{0.150} & \textbf{0.237} \\
 & 192 & \underline{0.165} & 0.255 & 0.165 & \underline{0.252} & \textbf{0.165} & \textbf{0.250} \\
 & 336 & 0.181 & 0.273 & \textbf{0.179} & \underline{0.267} & \underline{0.180} & \textbf{0.266} \\
 & 720 & 0.214 & 0.303 & \textbf{0.212} & \underline{0.296} & \underline{0.213} & \textbf{0.295} \\
\cmidrule{2-8}
 & Avg & 0.178 & 0.268 & \textbf{0.176} & \underline{0.263} & \underline{0.177} & \textbf{0.262} \\
\midrule
\multirow{5}{*}{Weather} & 96 & 0.178 & 0.219 & \underline{0.171} & \underline{0.205} & \textbf{0.171} & \textbf{0.205} \\
 & 192 & 0.227 & 0.259 & \underline{0.224} & \underline{0.253} & \textbf{0.220} & \textbf{0.248} \\
 & 336 & 0.283 & 0.300 & \underline{0.278} & \underline{0.292} & \textbf{0.278} & \textbf{0.292} \\
 & 720 & 0.359 & 0.349 & \underline{0.355} & \underline{0.344} & \textbf{0.355} & \textbf{0.343} \\
\cmidrule{2-8}
 & Avg & 0.262 & 0.282 & \underline{0.257} & \underline{0.274} & \textbf{0.256} & \textbf{0.272} \\
\bottomrule
\end{tabular}}
\end{table}

Tables~\ref{tab:appendix-loss-dlinear} and
\ref{tab:appendix-loss-itransformer} provide additional comparisons of
Sobolev Loss with DBLoss and DTSN using DLinear and iTransformer. The
datasets and forecasting horizons are consistent with those used in the loss
comparison in the main paper. For each backbone--dataset--horizon setting, the
data processing, model configuration, optimization procedure, and
validation-based checkpoint selection are kept unchanged across losses.

For DBLoss, we adopt the released positive weighting coefficient whenever
the official implementation provides a corresponding backbone and dataset
configuration. For settings outside the scope of the original experiments,
we select this coefficient according to validation MSE. DTSN was originally
developed for single-step forecasting; we therefore reproduce its
loss formulation and apply it independently to each step of the multi-step
forecast, without modifying the forecasting backbone. The TILDE-Q results in
the main paper are taken from the original study, whereas the DBLoss and DTSN
results reported here are reproduced under our experimental pipeline.

Overall, Sobolev Loss delivers the strongest performance across the evaluated
settings for both DLinear and iTransformer, outperforming DBLoss and DTSN on
most dataset--horizon combinations. These results demonstrate its consistent
effectiveness across different forecasting architectures.
\section{Extended Ablation Results}
\label{app:extended-ablation}

\begin{table*}[t]
\centering
\scriptsize
\setlength{\tabcolsep}{2.0pt}
\caption{Extended ablation results for Autoformer and DLinear over all forecasting horizons. The four objectives are MSE, $\mathrm{MSE}+\mathcal L_d$, $\mathcal L_f+\mathcal L_r$, and the complete Sobolev Loss. Lower values are better.}
\label{tab:appendix-ablation}
\resizebox{\textwidth}{!}{%
\begin{tabular}{c|c|cc|cc|cc|cc|cc|cc|cc|cc}
\toprule
\multicolumn{2}{c|}{Model} & \multicolumn{8}{c|}{Autoformer} & \multicolumn{8}{c}{DLinear} \\
\midrule
\multicolumn{2}{c|}{Objective} & \multicolumn{2}{c|}{MSE} & \multicolumn{2}{c|}{MSE+$\mathcal L_d$} & \multicolumn{2}{c|}{$\mathcal L_f+\mathcal L_r$} & \multicolumn{2}{c|}{Sobolev} & \multicolumn{2}{c|}{MSE} & \multicolumn{2}{c|}{MSE+$\mathcal L_d$} & \multicolumn{2}{c|}{$\mathcal L_f+\mathcal L_r$} & \multicolumn{2}{c}{Sobolev} \\
\midrule
\multicolumn{2}{c|}{Metric} & MSE & MAE & MSE & MAE & MSE & MAE & MSE & MAE & MSE & MAE & MSE & MAE & MSE & MAE & MSE & MAE \\
\midrule
\multirow{4}{*}{ETTh2} & 96 & 0.499 & 0.486 & 0.344 & 0.384 & \textbf{0.335} & \underline{0.374} & \underline{0.336} & \textbf{0.374} & 0.361 & 0.411 & 0.360 & 0.410 & \underline{0.303} & \underline{0.354} & \textbf{0.303} & \textbf{0.354} \\
 & 192 & 0.649 & 0.552 & \underline{0.410} & \underline{0.422} & 0.419 & 0.426 & \textbf{0.403} & \textbf{0.414} & 0.489 & 0.484 & 0.489 & 0.484 & \underline{0.391} & \underline{0.410} & \textbf{0.389} & \textbf{0.409} \\
 & 336 & 0.718 & 0.620 & 0.458 & 0.463 & \underline{0.444} & \underline{0.450} & \textbf{0.434} & \textbf{0.444} & 0.612 & 0.552 & 0.612 & 0.551 & \underline{0.454} & \underline{0.458} & \textbf{0.450} & \textbf{0.456} \\
 & 720 & 0.961 & 0.696 & 0.458 & 0.474 & \textbf{0.435} & \textbf{0.451} & \underline{0.440} & \underline{0.455} & 0.850 & 0.666 & 0.852 & 0.666 & \underline{0.599} & \underline{0.544} & \textbf{0.539} & \textbf{0.520} \\
\midrule
\multirow{4}{*}{ETTm1} & 96 & 0.466 & 0.469 & 0.458 & 0.458 & \underline{0.432} & \underline{0.429} & \textbf{0.389} & \textbf{0.419} & 0.347 & 0.373 & 0.346 & 0.373 & \underline{0.333} & \underline{0.351} & \textbf{0.332} & \textbf{0.351} \\
 & 192 & \textbf{0.543} & \underline{0.498} & 0.651 & 0.539 & 0.591 & 0.503 & \underline{0.551} & \textbf{0.477} & 0.383 & 0.391 & 0.382 & 0.391 & \underline{0.377} & \textbf{0.373} & \textbf{0.376} & \underline{0.374} \\
 & 336 & 0.881 & 0.626 & 0.670 & 0.554 & \underline{0.567} & \underline{0.490} & \textbf{0.505} & \textbf{0.458} & 0.414 & 0.413 & 0.414 & 0.413 & \underline{0.408} & \textbf{0.395} & \textbf{0.406} & \underline{0.396} \\
 & 720 & 0.668 & 0.550 & 0.557 & 0.492 & \underline{0.554} & \underline{0.481} & \textbf{0.508} & \textbf{0.463} & 0.472 & 0.449 & 0.472 & 0.449 & \underline{0.469} & \textbf{0.433} & \textbf{0.466} & \underline{0.434} \\
\midrule
\multirow{4}{*}{ETTm2} & 96 & 0.285 & 0.346 & 0.214 & 0.295 & \underline{0.213} & \underline{0.294} & \textbf{0.211} & \textbf{0.291} & 0.199 & 0.299 & 0.198 & 0.299 & \underline{0.182} & \underline{0.258} & \textbf{0.182} & \textbf{0.258} \\
 & 192 & 0.299 & 0.348 & 0.269 & 0.327 & \underline{0.268} & \underline{0.326} & \textbf{0.267} & \textbf{0.324} & 0.289 & 0.366 & 0.289 & 0.366 & \underline{0.245} & \underline{0.303} & \textbf{0.245} & \textbf{0.303} \\
 & 336 & 0.363 & 0.387 & 0.324 & 0.360 & \underline{0.320} & \underline{0.357} & \textbf{0.319} & \textbf{0.356} & 0.391 & 0.433 & 0.391 & 0.433 & \underline{0.307} & \underline{0.350} & \textbf{0.307} & \textbf{0.350} \\
 & 720 & 0.512 & 0.471 & 0.419 & 0.414 & \underline{0.418} & \underline{0.413} & \textbf{0.418} & \textbf{0.413} & 0.559 & 0.526 & 0.558 & 0.525 & \underline{0.413} & \underline{0.420} & \textbf{0.411} & \textbf{0.420} \\
\bottomrule
\end{tabular}}
\end{table*}

Table~\ref{tab:appendix-ablation} expands the averaged ablation in the main
paper to every prediction horizon for Autoformer and DLinear. Directly adding
Differential Loss to MSE is not uniformly stable, especially when the
pointwise and differential terms act on the same raw output without an
explicit scale separation. In contrast, $\mathcal L_f+\mathcal L_r$ usually
provides a substantial improvement by separating the differentiable
reconstruction from the residual component. Adding $\mathcal L_d$ to this
decomposition produces the complete objective and generally gives the best or
second-best result. Occasional reversals at individual horizons indicate that
the components are complementary rather than independently guaranteed to
improve every numerical metric.

\section{More Results on Hyperparameter Sensitivity Analysis}
\label{app:extended-sensitivity}

\subsection{Sensitivity to $\alpha$}

\begin{figure}[t]
  \centering
  \includegraphics[width=\columnwidth]{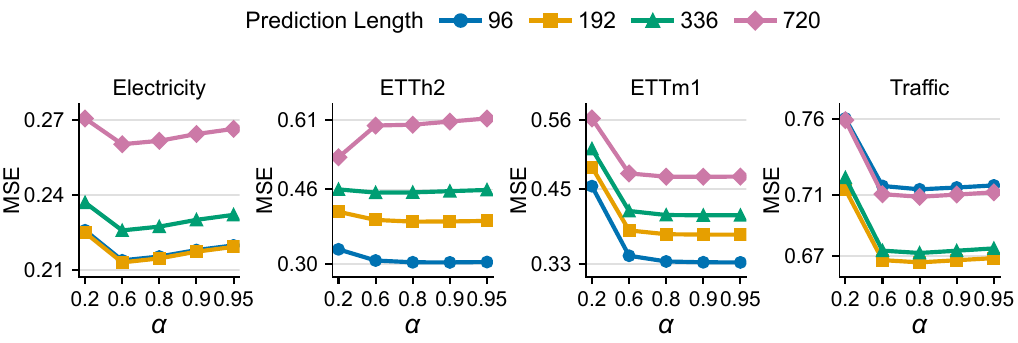}
  \caption{Sensitivity to $\alpha$ using DLinear. Each panel reports MSE for
  horizons $L\in\{96,192,336,720\}$.}
  \label{fig:appendix-alpha-sensitivity}
\end{figure}

Figure~\ref{fig:appendix-alpha-sensitivity} reports DLinear on Electricity,
ETTh2, ETTm1, and Traffic. The tested values are
$\alpha\in\{0.2,0.6,0.8,0.9,0.95\}$. Increasing $\alpha$ from 0.2 often
produces a clear gain, after which the curves form a broad plateau. The best
value remains dataset-dependent: smaller $\alpha$ assigns more weight to
Residual Loss and can be useful when the residual retains predictable
information, whereas larger values emphasize the reconstructed function and
its differential behavior.

\subsection{Sensitivity to $m$}
\begin{figure}[t]
  \centering
  \includegraphics[width=\columnwidth]{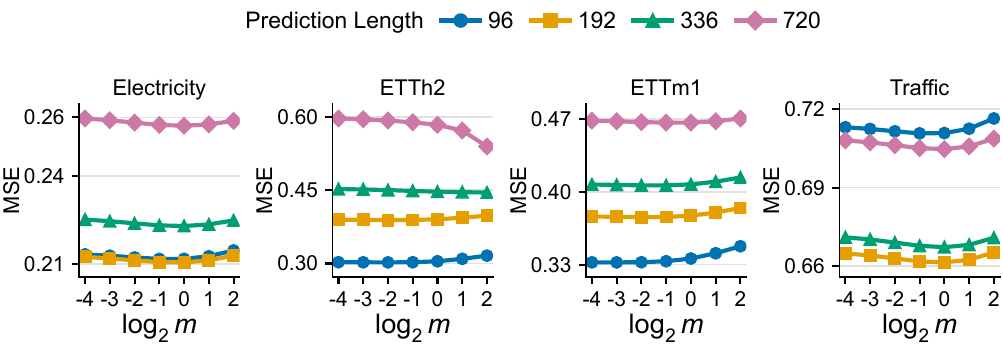}
  \caption{Sensitivity to $m$ using DLinear. Each panel reports MSE for
  horizons $L\in\{96,192,336,720\}$.}
  \label{fig:appendix-m-sensitivity}
\end{figure}

Figure~\ref{fig:appendix-m-sensitivity} examines
$m\in\{2^{-4},2^{-3},2^{-2},2^{-1},2^{0},2^{1},2^{2}\}$ to characterize the
effect of Differential Loss when it is active. During hyperparameter
selection, we additionally allow $m=0$, which removes Differential Loss while
retaining Reconstruction Function Loss and Residual Loss. Intermediate
positive values are typically competitive over a broad range, although the
preferred strength remains dataset- and horizon-dependent. Large values may
overemphasize derivative agreement and slightly weaken value fitting for some
long-horizon settings.

\section{Temporal-Fidelity Evaluation}
\label{app:temporal-fidelity}

\begin{table*}[t]
\centering
\scriptsize
\caption{Additional temporal-fidelity results. TDI is lower-is-better, whereas PCC and DAcc are higher-is-better.}
\label{tab:appendix-temporal-metrics}
\resizebox{\textwidth}{!}{%
\begin{tabular}{c|c|cc|cc|cc|cc|cc|cc}
\toprule
\multicolumn{2}{c|}{Model} & \multicolumn{6}{c|}{DLinear} & \multicolumn{6}{c}{iTransformer} \\
\midrule
\multicolumn{2}{c|}{Metric} & \multicolumn{2}{c|}{TDI} & \multicolumn{2}{c|}{PCC} & \multicolumn{2}{c|}{DAcc} & \multicolumn{2}{c|}{TDI} & \multicolumn{2}{c|}{PCC} & \multicolumn{2}{c}{DAcc} \\
\midrule
\multicolumn{2}{c|}{Loss} & MSE & Sobolev & MSE & Sobolev & MSE & Sobolev & MSE & Sobolev & MSE & Sobolev & MSE & Sobolev \\
\midrule
\multirow{5}{*}{ETTh1} & 96 & 2.686 & \textbf{2.429} & 0.537 & \textbf{0.546} & 0.553 & \textbf{0.558} & 2.397 & \textbf{2.343} & 0.547 & \textbf{0.547} & \textbf{0.557} & 0.553 \\
 & 192 & 6.447 & \textbf{5.472} & 0.503 & \textbf{0.512} & 0.549 & \textbf{0.555} & 4.673 & \textbf{4.530} & 0.511 & \textbf{0.515} & 0.547 & \textbf{0.547} \\
 & 336 & 14.144 & \textbf{12.452} & 0.472 & \textbf{0.483} & 0.542 & \textbf{0.550} & 8.876 & \textbf{8.444} & 0.485 & \textbf{0.487} & 0.539 & \textbf{0.539} \\
 & 720 & 48.754 & \textbf{45.626} & 0.416 & \textbf{0.428} & 0.539 & \textbf{0.549} & 12.600 & \textbf{11.656} & 0.455 & \textbf{0.463} & 0.531 & \textbf{0.536} \\
\cmidrule{2-14}
 & Avg & 18.008 & \textbf{16.495} & 0.482 & \textbf{0.492} & 0.546 & \textbf{0.553} & 7.137 & \textbf{6.743} & 0.500 & \textbf{0.503} & 0.543 & \textbf{0.544} \\
\midrule
\multirow{5}{*}{ETTm2} & 96 & 8.180 & \textbf{5.885} & 0.374 & \textbf{0.414} & 0.346 & \textbf{0.352} & 6.349 & \textbf{5.653} & 0.373 & \textbf{0.420} & 0.314 & \textbf{0.335} \\
 & 192 & 21.734 & \textbf{12.064} & 0.330 & \textbf{0.385} & 0.344 & \textbf{0.350} & 13.122 & \textbf{10.920} & 0.343 & \textbf{0.395} & 0.309 & \textbf{0.331} \\
 & 336 & 50.212 & \textbf{25.908} & 0.297 & \textbf{0.354} & 0.344 & \textbf{0.349} & 27.206 & \textbf{23.900} & 0.315 & \textbf{0.365} & 0.308 & \textbf{0.324} \\
 & 720 & 145.305 & \textbf{91.504} & 0.271 & \textbf{0.302} & \textbf{0.343} & 0.321 & 66.584 & \textbf{55.647} & 0.279 & \textbf{0.309} & 0.307 & \textbf{0.328} \\
\cmidrule{2-14}
 & Avg & 56.357 & \textbf{33.840} & 0.318 & \textbf{0.364} & \textbf{0.344} & 0.343 & 28.315 & \textbf{24.030} & 0.328 & \textbf{0.372} & 0.309 & \textbf{0.329} \\
\midrule
\multirow{5}{*}{Weather} & 96 & 14.577 & \textbf{13.133} & 0.314 & \textbf{0.327} & \textbf{0.435} & 0.420 & 12.181 & \textbf{11.475} & 0.341 & \textbf{0.357} & 0.410 & \textbf{0.430} \\
 & 192 & 24.071 & \textbf{21.783} & 0.320 & \textbf{0.323} & \textbf{0.438} & 0.420 & 22.498 & \textbf{21.312} & 0.337 & \textbf{0.357} & 0.407 & \textbf{0.428} \\
 & 336 & 46.495 & \textbf{41.587} & 0.300 & \textbf{0.301} & \textbf{0.439} & 0.413 & 42.139 & \textbf{40.111} & 0.317 & \textbf{0.335} & 0.407 & \textbf{0.423} \\
 & 720 & \textbf{110.028} & 112.009 & 0.291 & \textbf{0.292} & \textbf{0.442} & 0.415 & 90.554 & \textbf{85.436} & 0.294 & \textbf{0.308} & 0.406 & \textbf{0.416} \\
\cmidrule{2-14}
 & Avg & 48.793 & \textbf{47.128} & 0.306 & \textbf{0.311} & \textbf{0.438} & 0.417 & 41.843 & \textbf{39.584} & 0.322 & \textbf{0.339} & 0.408 & \textbf{0.424} \\
\bottomrule
\end{tabular}}
\end{table*}

\subsection{Definitions of Temporal-Fidelity Metrics}

Let $y,\hat y\in\mathbb R^L$ denote a target series and its corresponding
forecast. We evaluate temporal fidelity using three complementary metrics:
Temporal Distortion Index (TDI) measures temporal displacement, Pearson
correlation coefficient (PCC) evaluates global trajectory agreement, and
directional accuracy (DAcc) assesses local directional consistency. Each
metric is computed independently for every sample--variable pair and then
averaged over the test set.

\paragraph{Temporal Distortion Index.}
TDI is derived from Dynamic Time Warping (DTW), which aligns two sequences
through a nonlinear temporal correspondence. Let $\Pi(y,\hat y)$ denote the
set of paths. Using squared Euclidean distance as the
local alignment cost, the optimal path is
\begin{equation}
  \pi^*=\arg\min_{\pi\in\Pi(y,\hat y)}
  \sum_{(i,j)\in\pi}(y_i-\hat y_j)^2.
\end{equation}
Based on this path, we compute
\begin{equation}
  \operatorname{TDI}(y,\hat y)
  =\frac{1}{|\pi^*|}\sum_{(i,j)\in\pi^*}(i-j)^2.
\end{equation}
TDI measures the average squared departure of the optimal alignment path from
the diagonal. A path close to the diagonal indicates that corresponding
patterns occur at similar timestamps, whereas a larger deviation indicates
greater temporal displacement. Therefore, lower TDI values are better.

\paragraph{Pearson Correlation Coefficient.}
PCC measures the global co-movement between the target and forecast after
removing their respective levels and scales:
\begin{equation}
  \operatorname{PCC}(y,\hat y)
  =\frac{\sum_{t=1}^{L}(y_t-\bar y)(\hat y_t-\bar{\hat y})}
  {\sqrt{\sum_{t=1}^{L}(y_t-\bar y)^2}
   \sqrt{\sum_{t=1}^{L}(\hat y_t-\bar{\hat y})^2}}.
\end{equation}
Its value ranges from $-1$ to $1$, with higher values indicating stronger
trajectory-level agreement. Unlike pointwise error metrics, PCC emphasizes
whether the forecast follows the overall variation of the target rather than
whether their absolute values are identical.

\paragraph{Directional Accuracy.}
DAcc evaluates agreement in consecutive directions of change. Writing
$\Delta y_t=y_t-y_{t-1}$ and
$\Delta\hat y_t=\hat y_t-\hat y_{t-1}$, we compute
\begin{equation}
  \operatorname{DAcc}(y,\hat y)
  =\frac{1}{L-1}\sum_{t=2}^{L}
  \mathbb I\!\left[
  \operatorname{sgn}(\Delta y_t)
  =\operatorname{sgn}(\Delta\hat y_t)
  \right].
  \label{eq:appendix-dacc}
\end{equation}
DAcc measures whether each predicted local change has the same rising,
falling, or unchanged direction as the target. Higher values are better.
Because it compares only the signs of consecutive increments, it evaluates
directional consistency rather than the magnitude of each change.

\subsection{Supplementary Temporal-Fidelity Results}
Table~\ref{tab:appendix-temporal-metrics} extends the evaluation in the main paper
from ETTh2 and ETTm1 to ETTh1, ETTm2, and Weather. Sobolev Loss improves TDI,
PCC, and DAcc across most model--horizon settings, providing broader evidence
that its accuracy gains are accompanied by improved temporal fidelity.

\section{Additional Forecasting Visualizations}
\label{app:forecasting-visualizations}
\begin{figure*}[t]
\centering
\includegraphics[width=0.9\textwidth]{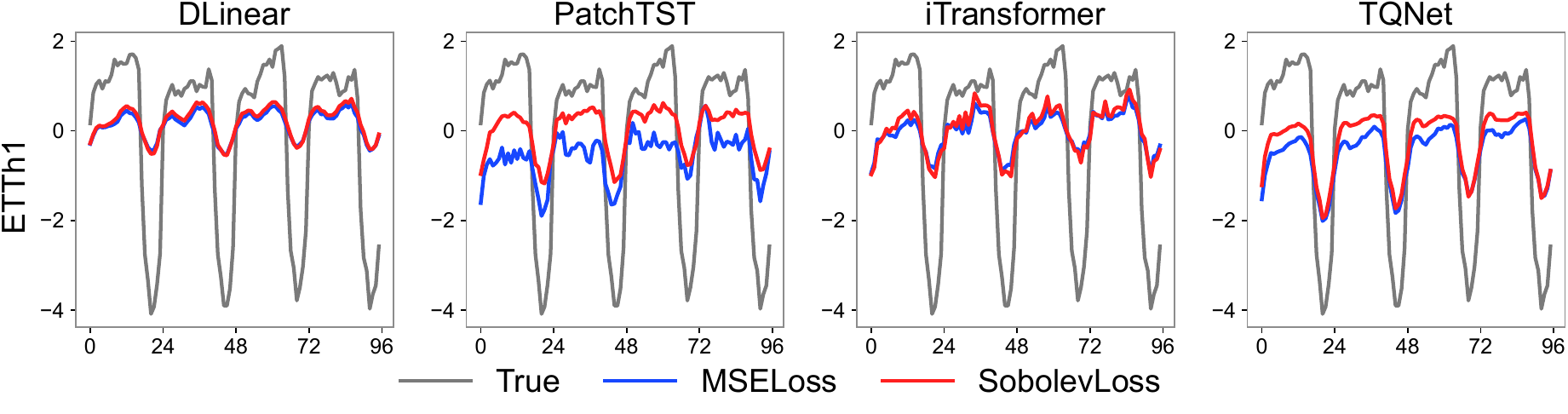}
\par\vspace{0.2em}
\includegraphics[width=0.9\textwidth]{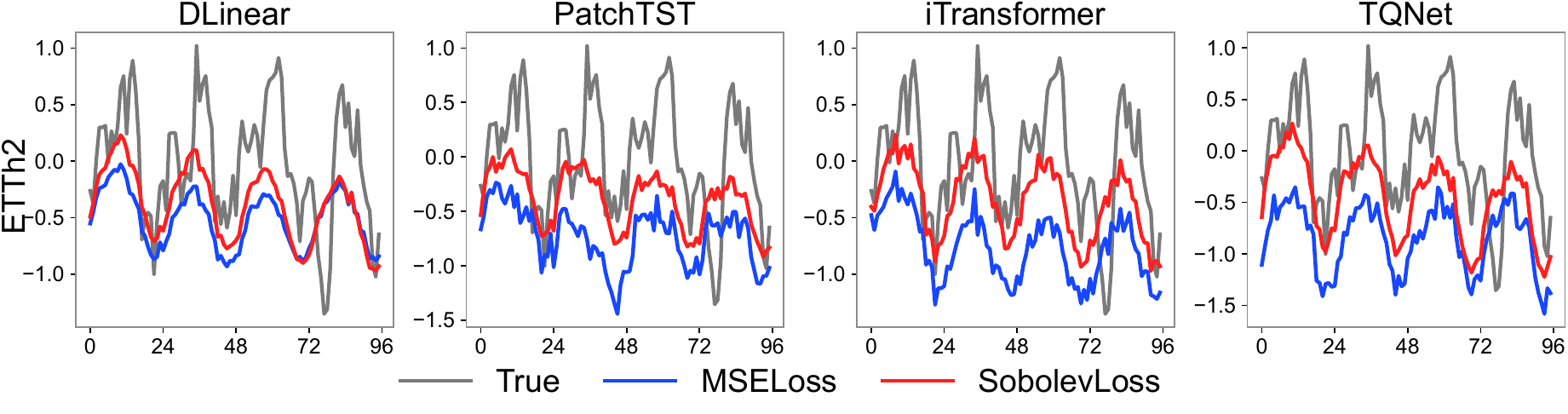}
\par\vspace{0.2em}
\includegraphics[width=0.9\textwidth]{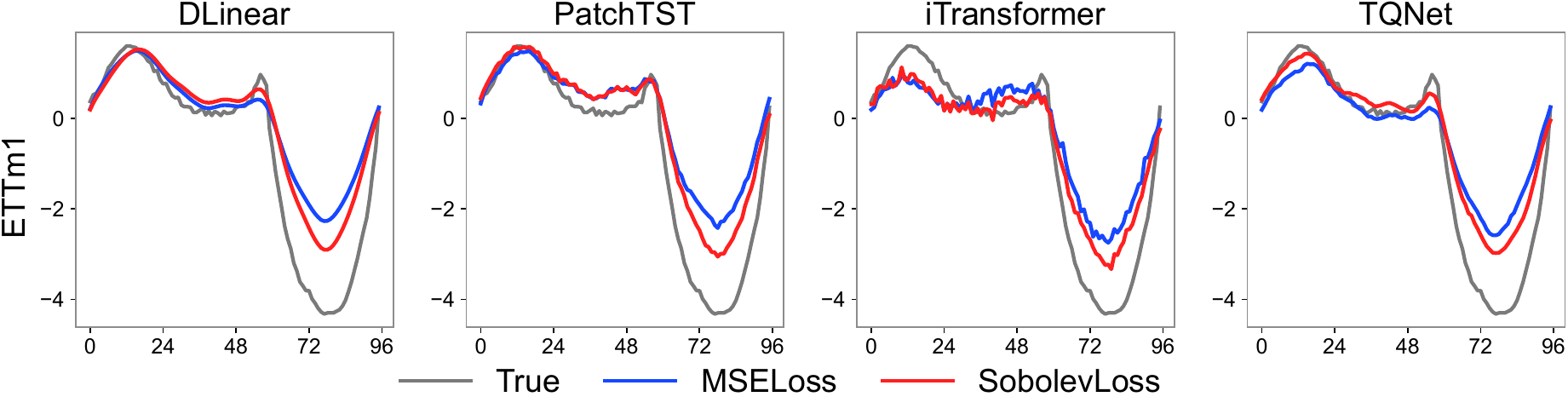}
\par\vspace{0.2em}
\includegraphics[width=0.9\textwidth]{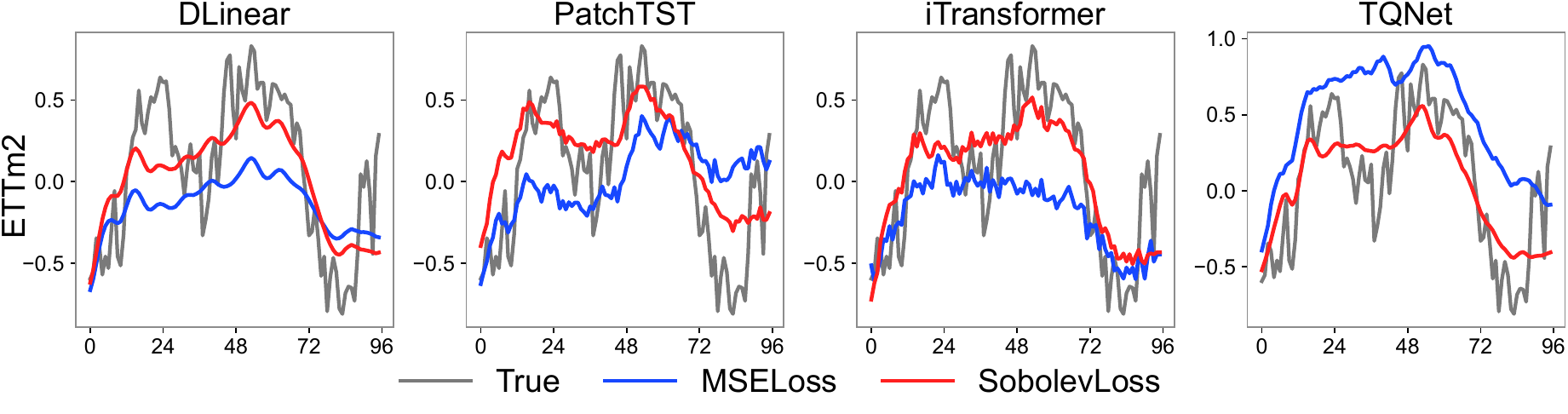}
\par\vspace{0.2em}
\includegraphics[width=0.9\textwidth]{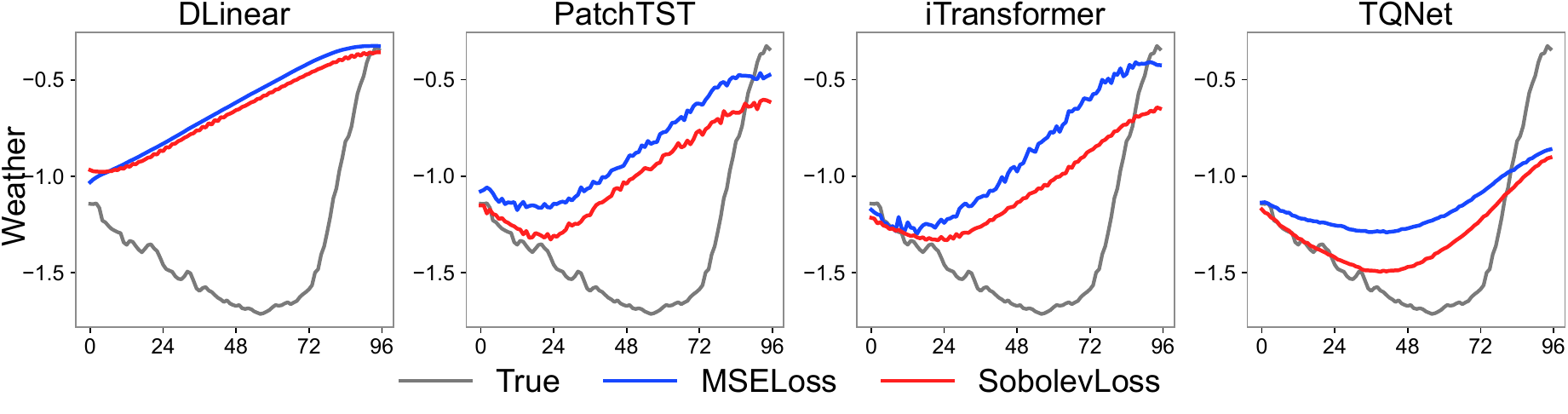}
\caption{Additional forecasting visualizations on ETTh1, ETTh2, ETTm1,
ETTm2, and Weather (top to bottom), comparing the target with forecasts
trained using MSE and Sobolev Loss.}
\label{fig:appendix-visualizations}
\end{figure*}

Figure~\ref{fig:appendix-visualizations} presents additional qualitative
comparisons covering rising and falling segments, turning points, and
oscillatory regions. Across these examples, Sobolev-trained forecasts follow
the target's local direction and curvature more closely. The improvement
reflects target-consistent temporal variation rather than indiscriminate
smoothing, which could suppress genuine peaks and turns.

\section{Computational Efficiency}
\label{app:efficiency}
\begin{table}[t]
\centering
\caption{Average training time per epoch on ETTh1 and Electricity over prediction horizons 96 and 720. Each entry is the arithmetic mean of the two horizon-specific measurements.}
\label{tab:appendix-efficiency}
\resizebox{\columnwidth}{!}{%
\begin{tabular}{c|cc|cc}
\toprule
Dataset & \multicolumn{2}{c|}{ETTh1} & \multicolumn{2}{c}{Electricity} \\
\midrule
Model & MSE (s) & Sobolev (s) & MSE (s) & Sobolev (s) \\
\midrule
Autoformer & 27.16 & 27.29 & 65.53 & 70.93 \\
DLinear & 3.00 & 3.29 & 17.65 & 19.99 \\
PatchTST & 4.76 & 5.29 & 218.50 & 223.79 \\
iTransformer & 4.23 & 4.69 & 45.52 & 56.30 \\
TimesNet & 13.83 & 14.72 & 874.64 & 878.82 \\
CycleNet & 1.13 & 1.24 & 14.00 & 18.30 \\
TQNet & 1.28 & 1.35 & 19.96 & 22.75 \\
\bottomrule
\end{tabular}}
\end{table}

Table~\ref{tab:appendix-efficiency} reports training time in seconds per epoch for all
seven deep backbones, averaged over prediction horizons 96 and 720. To cover
different computational regimes, we conduct a comprehensive evaluation on
a lightweight dataset and a computationally demanding dataset. Each comparison
uses the same experimental settings, so
the measured difference primarily reflects the additional loss computation.
The reconstruction matrices $W$ and $W_1$ are precomputed and cached for the
selected bandwidth. During training, Sobolev Loss applies these fixed
operators to predictions and targets to evaluate its three components. 
Although Sobolev Loss
introduces a modest increase in training time, the consistent forecasting
improvements obtained with this limited overhead make the additional cost
practically worthwhile.